\documentclass[lettersize,journal]{IEEEtran}
\pdfoutput=1
\usepackage{amsmath,amsfonts}
\usepackage{algorithm}
\usepackage{array}
\usepackage{textcomp}
\usepackage{stfloats}
\usepackage{url}
\usepackage{verbatim}
\usepackage{graphicx}
\usepackage{cite}
\usepackage{booktabs}
\usepackage{multirow}
\usepackage{makecell}
\usepackage{stackengine}
\usepackage{threeparttable}
\usepackage{xcolor} 
\usepackage{tikz}
\usepackage{soul}
\usepackage[normalem]{ulem}
\usepackage{diagbox}
\usepackage{subfig}
\usepackage{esvect}
\usepackage{algpseudocode}  
\usepackage[colorlinks,
bookmarksopen,
bookmarksnumbered,
citecolor=blue,
linkcolor=red,
urlcolor=red]{hyperref}
\usepackage{bookmark}
\usepackage{arydshln}
\usepackage{stfloats}
\hypersetup{pdfborder={0 0 0}}

\hypersetup{hidelinks,
	colorlinks=true,
	allcolors=black,
	pdfstartview=Fit,
	breaklinks=true}
	
\definecolor{lime}{HTML}{A6CE39}

\DeclareRobustCommand{\orcidicon}{	
\begin{tikzpicture}
\draw[lime, fill=lime] (0,0)
circle[radius=0.16]
node[white]{{\fontfamily{qag}\selectfont \tiny \.{I}D}};
\end{tikzpicture}
\hspace{-2mm}
}

\foreach \x in {A, ..., Z}{%
\expandafter\xdef\csname orcid\x\endcsname{\noexpand\href{https://orcid.org/\csname orcidauthor\x\endcsname}{\noexpand\orcidicon}}
}

\begin{document}

\title{GyroViBA: Gyroscope-Guided Correspondence and Differentiable Bundle Adjustment for Visual Odometry}

\author{
	 Yuqing Wang\hspace{-1.5mm}\orcidA{},~\IEEEmembership{Graduate Student Member, IEEE}, Xiaoji Niu\hspace{-1.5mm}\orcidF{}, ~\IEEEmembership{Member,~IEEE}, Yan Wang*\hspace{-1.5mm}\orcidB{}, Hailiang Tang\hspace{-1.5mm}\orcidC{}, Jian Kuang\hspace{-1.5mm}\orcidH{},and Tisheng Zhang\hspace{-1.5mm}\orcidG{},~\IEEEmembership{Member,~IEEE}
	\thanks{Yuqing Wang is with the GNSS Research Center, Wuhan University,	Wuhan 430079, China, and also with the Electronic Information School, Wuhan University, Wuhan 430079, China (e-mail: m18071357432@163.com).}
	\thanks{Tisheng Zhang and Xiaoji Niu are with the GNSS Research Center, Wuhan University, Wuhan 430079, China, also with the Electronic Information School, Wuhan University, Wuhan 430079, China, also with Hubei Technology Innovation Center for Spatiotemporal Information and Positioning Navigation, Wuhan 430079, China, and also with Hubei Luojia Laboratory, Wuhan 430079, China (e-mail: zts@whu.edu.cn; xjniu@whu.edu.cn).}
	\thanks{Yan Wang, Hailiang Tang, Jian Kuang, are with the GNSS Research Center, Wuhan University, Wuhan 430079, China, also with the Hubei Technology Innovation Center for Spatiotemporal Information and Positioning Navigation (e-mail: wystephen@whu.edu.cn, thl@whu.edu.cn, kuang@whu.edu.cn).}
}


\markboth{Journal of \LaTeX\ Class Files,~Vol.~14, No.~8, August~2021}%
{Shell \MakeLowercase{\textit{et al.}}: A Sample Article Using IEEEtran.cls for IEEE Journals}

\IEEEpubid{}

\maketitle

\begin{abstract}
Aggressive camera motion, particularly rapid rotation during exposure, can cause severe motion blur, degrading visual structures and feature correspondence. Since bundle adjustment (BA) relies on available visual observations, it cannot recover motion information lost in severely blurred images. To address this limitation, we propose GyroViBA, a gyroscope-guided self-supervised visual odometry (VO) framework that exploits complementary rotational information for both feature correspondence estimation and geometric learning. In the frontend, gyroscope-derived inter-frame rotations are projected onto the image plane to predict feature locations, which are refined through visual matching. Prediction residuals and propagated gyroscope uncertainty are further used to adapt the search radius, image pyramid, and patch size. In the backend, gyroscope-derived rotation constraints are jointly optimized with visual reprojection factors through differentiable BA, enabling geometric gradients to supervise feature learning without ground-truth poses or correspondence annotations. Extensive experiments on UZH-FPV and VCU-RVI Motion demonstrate the effectiveness of GyroViBA. Compared with the strongest baselines, it reduces average ATE and ARE by 15.5\% and 23.3\%, respectively, on UZH-FPV. On VCU-RVI Motion, it successfully processes all six sequences, reducing ATE and ARE by 39.2\% and 23.1\%, respectively, compared with KLT. Experiments on self-collected GoPro sequences further validate the complementary contributions of gyroscope-assisted correspondence prediction and rotation-constrained learning, particularly under high angular motion.
\end{abstract}


\section{Introduction}\label{I}

\begin{figure*}
	\centering
	{\includegraphics[width=0.9\linewidth]{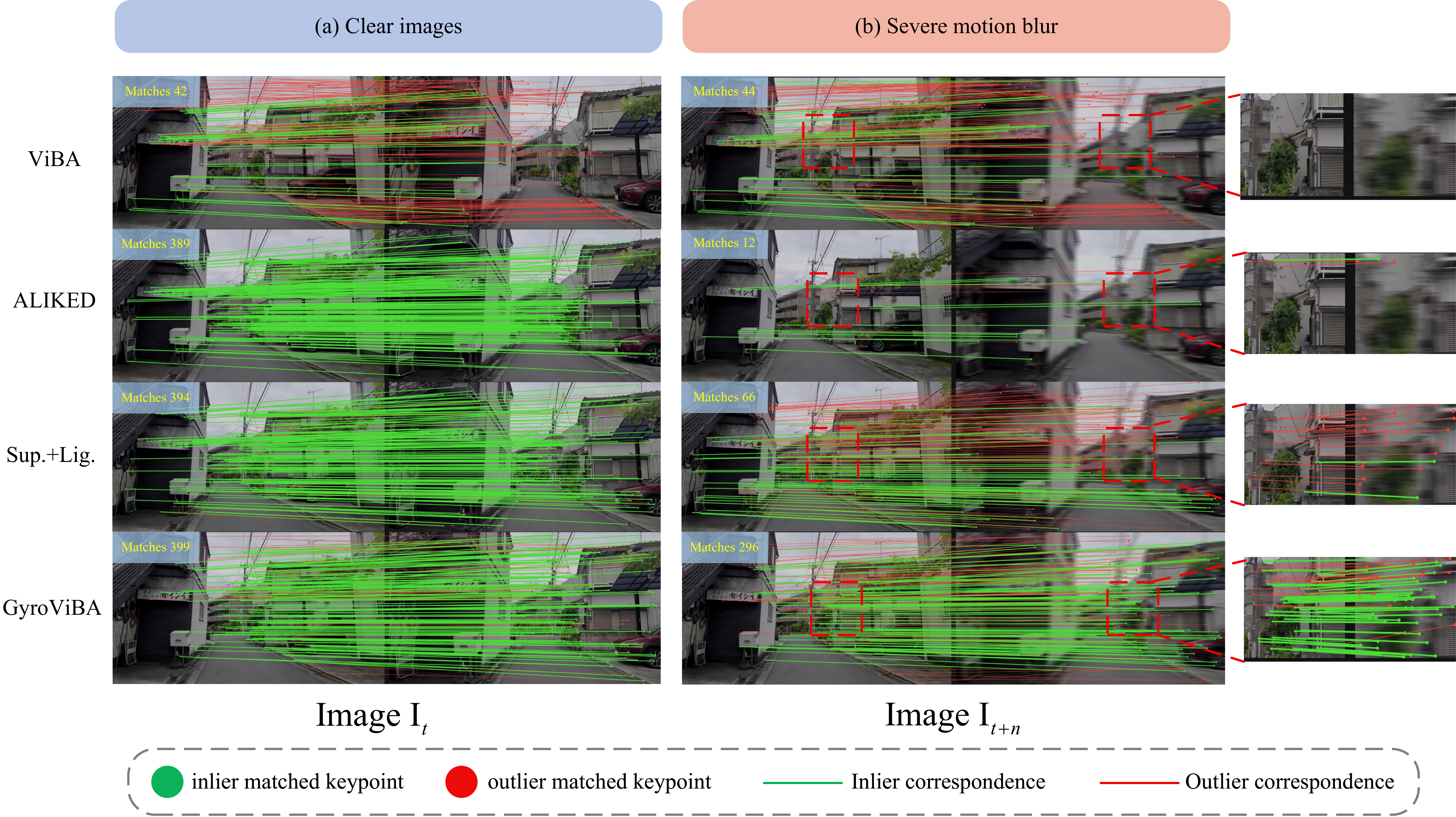}}
 \caption{Visual correspondence under normal motion (left) and rapid rotation with severe motion blur (right). A total of 1,024 initial feature points are used for matching. GyroViBA improves matching robustness using gyroscope-derived motion priors. Green and red lines denote inliers and outliers, respectively, based on a 1.5-pixel projection-error threshold.}
	\label{fig:motivation}
\end{figure*}

\IEEEPARstart{V}{isual} correspondence provides the fundamental measurements for visual odometry (VO), supporting relative pose estimation, triangulation, and bundle adjustment (BA). Recent learning-based local feature and matching methods, such as SuperPoint \cite{superpoint}, ALIKED \cite{aliked}, SuperGlue \cite{superglue}, and LightGlue \cite{lightglue}, have substantially improved correspondence estimation under viewpoint and illumination changes. However, their effectiveness still fundamentally relies on the availability of distinguishable visual structures. Under aggressive camera motion, particularly rapid rotation, large inter-frame feature displacement makes correspondence estimation increasingly difficult. More critically, the rotational motion during image exposure introduces severe motion blur, which destroys local image structures and weakens the discriminability of feature representations. These effects are particularly detrimental to visual odometry, as unreliable or insufficient correspondences directly compromise the geometric constraints required for camera motion estimation. Once visual observations become severely degraded, even advanced feature detection and matching methods may fail to establish sufficient geometrically consistent correspondences. Fig.~\ref{fig:motivation} illustrates this degradation under aggressive camera motion, where conventional visual matching methods struggle to maintain reliable correspondences in the presence of severe motion blur.

To improve the geometric consistency of learned visual representations, recent studies have increasingly integrated geometric optimization into learning-based visual estimation. BA-Net \cite{banet} incorporates differentiable bundle adjustment into an end-to-end learning framework, while DROID-SLAM \cite{droid} and DPVO \cite{dpvo} combine learned correspondence estimation with iterative geometric optimization. Differentiable optimization frameworks such as Theseus \cite{theseus} further enable geometric objectives to supervise upstream representations. Along this direction, our previous ViBA framework \cite{viba} embeds implicitly differentiable BA into sparse feature learning, allowing reprojection errors from optimized geometry to supervise feature representations using unlabeled image sequences. Despite these advances, geometry-driven visual learning remains fundamentally dependent on the quality and availability of visual observations. In particular, BA optimizes camera poses and scene geometry based on the provided measurements, but cannot recover reliable motion information from visual structures that have already been severely degraded or lost. When rapid rotation and motion blur lead to unreliable correspondences, the resulting geometric constraints become insufficient or inaccurate, limiting both pose optimization and the effectiveness of geometric supervision for feature learning. This limitation cannot be fundamentally eliminated merely by increasing the capacity of visual feature representations, since the underlying problem originates from the degradation of the visual measurements themselves. Consequently, improving feature learning under aggressive motion requires complementary motion information beyond purely visual observations.

Gyroscope measurements provide such complementary information by directly capturing angular motion independently of image appearance. Unlike visual features, gyroscope measurements remain informative about camera rotation even when rapid motion severely degrades image structures through motion blur. By integrating angular velocity over an inter-frame interval, relative camera rotation can be estimated and used to predict the rotational component of feature displacement. This provides a physically grounded motion prior that is particularly valuable when appearance-based matching becomes unreliable. Previous studies have exploited gyroscope-derived rotations to improve feature tracking under fast camera ego-motion \cite{hwangbo2011gyro}, incorporated gyro-predicted optical flow into tracking objectives as a regularization prior \cite{poling2016gyro}, and employed inertial prediction and correction for efficient multi-feature tracking \cite{fastmultifeature}. In visual--inertial odometry, inertial measurements are also commonly incorporated into backend optimization through preintegration \cite{preintegration,vinsmono,orbslam3}. These studies demonstrate the complementary role of inertial measurements in visual tracking and motion estimation. Nevertheless, gyroscope-derived rotation alone cannot fully characterize feature displacement because of translation-induced parallax, sensor noise, calibration errors, and temporal misalignment. Therefore, gyroscope information should complement rather than replace visual observations. More importantly, how to exploit gyroscope measurements not only to preserve reliable visual correspondences under aggressive motion, but also to incorporate independent rotational information into differentiable geometric optimization for self-supervised feature learning, remains insufficiently explored.

To address these limitations, we propose \textbf{GyroViBA}, a gyroscope-guided self-supervised visual odometry framework that exploits complementary visual and rotational information in both feature correspondence estimation and differentiable geometric learning. In the frontend, relative rotations integrated from gyroscope measurements are projected into the image plane to predict the locations of previously observed features, providing motion-informed initial estimates even under severe visual degradation. Rather than directly relying on rotational prediction, which cannot fully account for translation-induced parallax and may be affected by sensing and synchronization errors, the predicted locations are further refined using visual observations. The residuals between gyroscope predictions and visual refinements are statistically characterized to estimate the deviation from the rotational motion prior. This information is subsequently used to adapt the correspondence search range, image pyramid configuration, and patch size according to the current motion condition. In the backend, gyroscope-derived relative rotation constraints are jointly optimized with visual reprojection factors through differentiable BA, introducing independent rotational information to complement potentially degraded visual geometric constraints. The optimized geometric residuals are propagated back to the visual frontend through implicit differentiation, enabling the feature representations to adapt to both visual consistency and rotational motion constraints without requiring ground-truth camera poses or correspondence annotations. By combining gyroscope-guided correspondence formation with rotation-constrained geometric learning, GyroViBA addresses the limitations of purely visual feature learning from both measurement formation and geometric supervision, improving robustness under aggressive camera motion and severe motion blur.

The main contributions of this work are summarized as follows:
\begin{itemize}
	\item We introduce gyroscope-derived motion priors into self-supervised visual correspondence learning to alleviate the circular dependency between visual correspondences and geometric supervision under aggressive camera motion. Specifically, two complementary mechanisms are developed:
	\begin{enumerate}
		\item A \textbf{gyroscope-guided adaptive correspondence strategy} that predicts feature locations using integrated inter-frame rotations and adaptively adjusts the matching process based on historical prediction residuals and rotational uncertainty, improving correspondence reliability under severe motion blur and large inter-frame displacement.
		
		\item A \textbf{differentiable visual--gyroscope bundle adjustment framework} that jointly optimizes visual reprojection and gyroscope-derived rotational constraints, enabling geometric gradients to supervise feature learning through implicit differentiation without ground-truth poses or manually annotated correspondences.
	\end{enumerate}

\item Extensive experiments on UZH-FPV, VCU-RVI Motion, and self-collected GoPro sequences evaluate the proposed framework in terms of correspondence quality, visual odometry accuracy, computational efficiency, and robustness under aggressive motion. Ablation studies further validate the individual and complementary contributions of the proposed components.
\end{itemize}

\section{Related Work}\label{II}

\subsection{Learning-Based Visual Correspondence}

Visual correspondence estimation is a fundamental component of visual localization, structure-from-motion, and visual odometry. Traditional approaches rely on handcrafted features, such as SIFT \cite{sift} and ORB \cite{orb}, to establish correspondences across images. With the development of deep learning, learning-based methods have substantially improved feature detection, description, and matching. Representative local feature methods, including SuperPoint \cite{superpoint}, D2-Net \cite{d2net}, R2D2 \cite{r2d2}, DISK \cite{disk}, ASLFeat \cite{aslfeat}, ALIKED \cite{aliked}, and XFeat \cite{xfeat}, learn discriminative feature representations for robust keypoint extraction and localization. Beyond local feature extraction, SuperGlue \cite{superglue} and LightGlue \cite{lightglue} introduce attention-based mechanisms to improve feature association, while detector-free methods, such as LoFTR \cite{loftr}, DKM \cite{dkm}, and RoMa \cite{roma}, establish correspondences directly from dense visual representations. Subsequent methods further improve matching efficiency and generalization \cite{efficientloftr,omniglue,gim,jamma}.

Despite these advances, existing visual correspondence methods fundamentally depend on the availability of distinguishable image structures. Under aggressive camera motion, large inter-frame displacement makes feature association more challenging, while rapid rotation during exposure introduces motion blur that degrades local structures and weakens descriptor discriminability. Consequently, correspondences may become inaccurate, sparse, or even unavailable, limiting the reliability of subsequent geometric estimation. Although more powerful feature representations and matching strategies can improve robustness to visual variations, they cannot fully compensate for information lost in severely blurred observations. This limitation motivates the use of complementary motion measurements to assist visual correspondence estimation when image-derived evidence becomes unreliable.

\subsection{Gyroscope-Aided Visual Tracking}

Unlike image-based motion estimation, gyroscopes directly measure angular velocity and provide high-rate rotational information independently of image appearance. Given camera--gyroscope calibration and temporal synchronization, these measurements can be integrated to estimate the relative rotation between image frames, providing a motion prior for predicting the rotational component of feature displacement. Early approaches incorporated inertial information into visual tracking, including inertial-assisted tracking \cite{klein2004fusion} and gyroscope-based image warping followed by KLT refinement \cite{hwangbo2011gyro}. Subsequent methods exploited gyroscope-derived motion through tracking regularization \cite{poling2016gyro}, camera--gyroscope calibration \cite{jia2014gyrocalib}, and feature-specific motion compensation \cite{pixelgyro}. More recent approaches combine inertial prediction with visual correction for multi-feature tracking \cite{fastmultifeature}. Beyond conventional tracking, GyroFlow \cite{gyroflow} and sensor-guided flow methods \cite{sensorguidedflow} further investigate the integration of gyroscope information into learning-based optical flow estimation.

These methods demonstrate that gyroscope measurements can provide valuable motion cues when visual observations are degraded. However, gyroscope-derived rotation only explains the rotational component of image motion and cannot fully account for translation-induced parallax. Moreover, measurement noise, calibration errors, and temporal misalignment may introduce discrepancies between gyro-predicted and actual feature positions. Therefore, gyroscope information is more appropriately treated as a complementary motion prior that guides visual correspondence search, rather than as a replacement for image-based feature observations. In particular, the residual between gyro-predicted positions and visually refined positions reflects the discrepancy between the rotational prediction and actual image motion. Exploiting this residual to adapt the correspondence search process provides a way to accommodate varying motion conditions and prediction uncertainty.

\subsection{Differentiable Geometric Learning for Visual Odometry}

Geometric optimization, particularly bundle adjustment (BA), plays a central role in visual odometry by refining camera poses and scene structure through multi-view constraints. Recent learning-based approaches increasingly integrate geometric optimization with learned visual representations. BA-Net \cite{banet} incorporates differentiable BA into end-to-end learning, while DROID-SLAM \cite{droid} and DPVO \cite{dpvo} combine learned correspondence estimation with iterative geometric optimization. Subsequent approaches further investigate correspondence refinement and robustness under challenging conditions \cite{mambavo,droidwild}. These methods demonstrate the potential of combining learned visual representations with geometric optimization for visual motion estimation.

More recently, differentiable optimization has provided a mechanism for converting geometric consistency into supervision for visual representation learning. Theseus \cite{theseus} offers a general framework for differentiating through nonlinear optimization, while our previous ViBA framework \cite{viba} employs implicitly differentiable BA to supervise sparse feature representations using unlabeled image sequences. By propagating optimization gradients to the feature extraction network, ViBA enables geometric constraints to guide feature learning without requiring ground-truth poses or manually annotated correspondences. Nevertheless, the geometric supervision in purely visual BA remains dependent on the quality of visual observations and their associated correspondences. When rapid rotation and motion blur severely degrade image structures, the resulting correspondence errors or missing constraints can undermine geometric optimization and, consequently, the supervision provided to feature learning. Importantly, BA optimizes geometry based on available measurements; it cannot recover reliable visual information that has already been lost due to severe image degradation.

In parallel, visual--inertial odometry methods incorporate inertial measurements into state estimation through preintegration and joint optimization \cite{preintegration,vinsmono,orbslam3}. However, using inertial measurements for geometric state estimation is different from exploiting them to improve the visual observations that drive correspondence-based learning. This leaves an important opportunity to integrate gyroscope information into both correspondence formation and differentiable geometric supervision. In contrast to approaches that use gyroscope measurements primarily for tracking assistance or inertial state estimation, GyroViBA incorporates gyroscope-derived rotational priors into both adaptive feature correspondence estimation and differentiable BA. By combining gyro-guided visual refinement with joint visual--gyroscope geometric optimization, it aims to improve correspondence reliability and provide complementary geometric supervision for self-supervised feature learning under aggressive camera motion.

\begin{figure*}
	\centering
	{\includegraphics[width=1\linewidth]{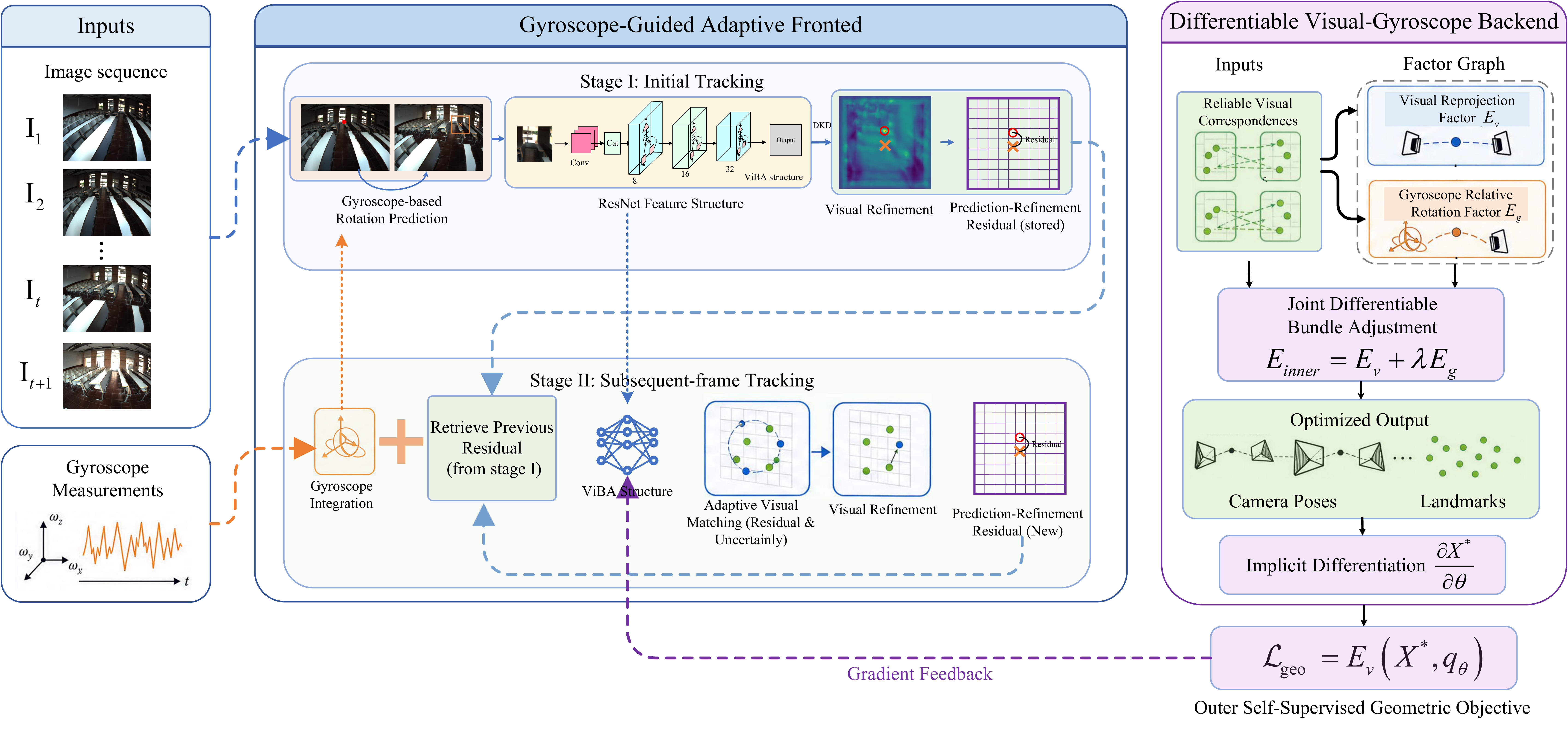}}
	\caption{Overall framework of GyroViBA. The frontend performs gyroscope-guided feature initialization between the first two frames, followed by residual- and uncertainty-guided adaptive tracking in subsequent frames. The backend jointly incorporates visual reprojection and gyroscope rotation constraints into differentiable bundle adjustment, where implicit differentiation enables self-supervised geometric learning of the feature network.}
	\label{fig:framework}
\end{figure*}

\section{Proposed Method}
\label{III}
\subsection{Overview of GyroViBA}
\label{III-A}

The overall architecture of GyroViBA is illustrated in Fig.~\ref{fig:framework}. The proposed framework consists of two main components: the gyroscope-guided adaptive feature correspondence module and the differentiable visual--gyroscope geometric optimization module. The first module employs gyroscope-based feature prediction and residual-guided adaptive matching to establish reliable visual correspondences. The second module jointly optimizes visual reprojection factors and gyroscope-derived rotation constraints through differentiable bundle adjustment, providing geometric supervision for feature representation learning.

\subsection{Gyroscope-Guided Adaptive Feature Correspondence}
\label{III-B}

The overall gyroscope-guided feature prediction and adaptive tracking procedure is illustrated in Fig.~\ref{fig:gyro_prediction}. Given two consecutive images $I_t$ and $I_{t+1}$, the gyroscope measurements are first integrated to estimate the relative camera rotation. The measured angular velocity is modeled as

\begin{equation}
	\boldsymbol{\omega}_m(t)
	=
	\boldsymbol{\omega}(t)
	+
	\mathbf{b}_g
	+
	\mathbf{n}_g,
\end{equation}
where $\boldsymbol{\omega}(t)$, $\mathbf{b}_g$, and $\mathbf{n}_g$ denote the true angular velocity, gyroscope bias, and measurement noise, respectively. The relative rotation is obtained through gyroscope integration:

\begin{equation}
	\Delta \mathbf{R}_{t,t+1}^{I}
	=
	\prod_k
	\operatorname{Exp}
	\left(
	(\boldsymbol{\omega}_{m,k}-\hat{\mathbf{b}}_g)^\wedge
	\Delta t_k
	\right),
\end{equation}
where $\hat{\mathbf{b}}_g$ denotes the estimated gyroscope bias and $(\cdot)^\wedge$ is the skew-symmetric operator. Given the camera--IMU extrinsic calibration, the relative rotation is transformed into the camera coordinate system. For a feature point $\mathbf{p}_t^i$ in the reference image, its gyroscope-predicted location is calculated as

\begin{equation}
	\mathbf{p}_{t+1}^{i,\mathrm{gyro}}
	=
	\pi
	\left(
	\mathbf{K}
	\Delta\mathbf{R}_{t,t+1}^{C}
	\mathbf{K}^{-1}
	\tilde{\mathbf{p}}_t^i
	\right),
\end{equation}
where $\mathbf{K}$ denotes the camera intrinsic matrix, $\tilde{\mathbf{p}}_t^i$ is the homogeneous feature coordinate, and $\pi(\cdot)$ represents perspective projection. As illustrated in Fig.~\ref{fig:gyro_prediction}(a), the gyroscope-derived rotation provides an initial prediction of feature locations in the subsequent image. For newly initialized tracks in the first frame interval, this prediction is used without historical residual compensation.

To further compensate for the displacement not explained by rotational prediction, we introduce a historical residual feedback mechanism. Let $\mathbf{e}_t^i$ denote the prediction--refinement residual obtained from the previous frame pair. The matching center for the current frame is defined as

\begin{equation}
	\mathbf{p}_{t+1}^{i,\mathrm{center}}
	=
	\mathbf{p}_{t+1}^{i,\mathrm{gyro}}
	+
	\gamma_t\mathbf{e}_t^i,
\end{equation}
where

\begin{equation}
	\gamma_t
	=
	\frac{\Delta t_{t,t+1}}
	{\Delta t_{t-1,t}}
\end{equation}
compensates for variations in consecutive frame intervals. For newly initialized tracks, the historical residual is initialized to zero, i.e., $\mathbf{e}_t^i=\mathbf{0}$. The matching center is therefore initially determined by gyroscope-based prediction, while subsequent predictions incorporate the scaled residual from the preceding tracking interval. As illustrated in Fig.~\ref{fig:gyro_prediction}(b), the historical residual shifts the gyroscope-predicted location to provide a more suitable initialization for subsequent visual matching.

Based on the predicted matching centers, two matching strategies are adopted for newly initialized and mature feature tracks, respectively. For newly initialized tracks, a two-stage coarse-to-fine bootstrap strategy is employed. Specifically, coarse matching is first performed on half-resolution images using $32\times32$ patches centered at the downsampled prediction locations. The coarse matching results are then mapped back to the original resolution and used to initialize fine matching with $32\times32$ patches. For mature tracks, adaptive pyramid-based matching is performed according to the estimated search range and current motion conditions. In both cases, the refined feature location is determined by maximizing the visual feature similarity:
\begin{figure*}
	\centering
	{\includegraphics[width=1\linewidth]{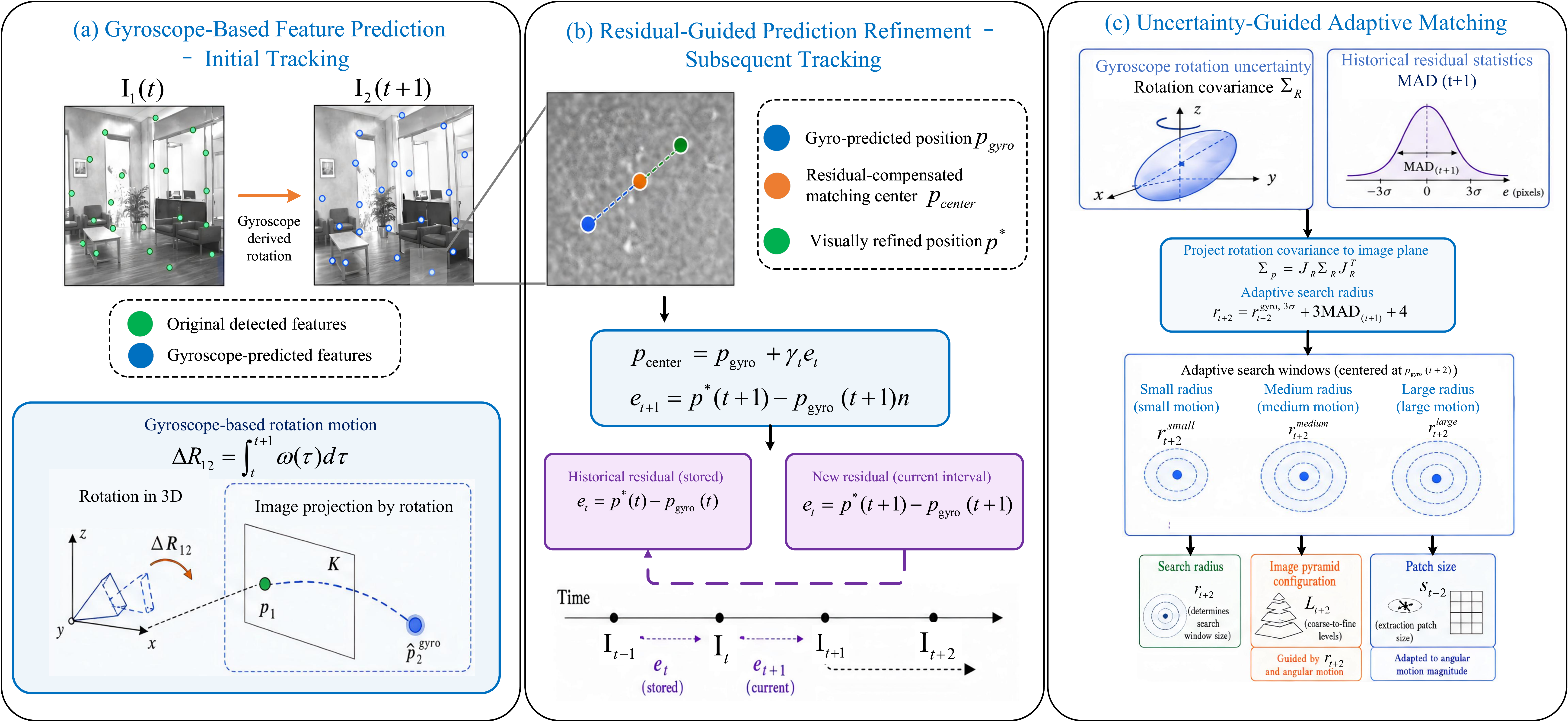}}
	\caption{Illustration of the proposed gyroscope-guided adaptive feature correspondence. The framework employs gyroscope-based rotation prediction for initial tracking, followed by residual-compensated prediction and uncertainty-aware adaptive matching in subsequent frames.}
	\label{fig:gyro_prediction}
\end{figure*}

\begin{equation}
	\mathbf{p}_{t+1}^{i,*}
	=
	\underset{\mathbf{q}\in\Omega_i}
	{\arg\max}
	\ \mathcal{S}_{\theta}
	\left(
	\mathbf{p}_t^i,\mathbf{q};
	I_t,I_{t+1}
	\right),
\end{equation}
where $\mathcal{S}_{\theta}(\cdot)$ denotes the matching score produced by the feature representation network and $\Omega_i$ represents the corresponding visual search region. The resulting correspondences are further processed by geometric outlier rejection.

After matching and geometric verification, the prediction--refinement residual is calculated as

\begin{equation}
	\mathbf{e}_{t+1}^i
	=
	\mathbf{p}_{t+1}^{i,*}
	-
	\mathbf{p}_{t+1}^{i,\mathrm{gyro}},
\end{equation}
and stored for the next tracking interval. Note that the residual is defined relative to the gyroscope-predicted location rather than the matching center containing the historical residual compensation. This distinction ensures that the residual represents the displacement not explained by the gyroscope-based rotational prediction.

To adapt the subsequent search configuration, the residual magnitudes of successfully tracked features are first calculated as

\begin{equation}
	d_{t+1}^{i}
	=
	\|\mathbf{e}_{t+1}^{i}\|_2.
\end{equation}

The median absolute deviation (MAD) of the residual magnitudes is then computed as

\begin{equation}
	\operatorname{MAD}_{t+1}
	=
	\operatorname{median}_{i}
	\left(
	\left|
	d_{t+1}^{i}
	-
	\operatorname{median}_{j}(d_{t+1}^{j})
	\right|
	\right).
\end{equation}

Meanwhile, the gyroscope rotation uncertainty is propagated into the image plane through first-order covariance propagation:

\begin{equation}
	\boldsymbol{\Sigma}_{p,t+1}^{\mathrm{gyro}}
	=
	\mathbf{J}_{R}
	\boldsymbol{\Sigma}_{R,t+1}
	\mathbf{J}_{R}^{\top},
\end{equation}
where $\boldsymbol{\Sigma}_{R,t+1}$ denotes the relative rotation covariance and $\mathbf{J}_{R}$ is the Jacobian of image projection with respect to rotational perturbations. The corresponding three-standard-deviation pixel search radius is denoted by $r_{t+1}^{\mathrm{gyro},3\sigma}$. By combining rotational uncertainty, historical residual dispersion, and an image-boundary margin, the search radius for the subsequent frame is determined as

\begin{equation}
	\boxed{
		r_{t+2}
		=
		r_{t+2}^{\mathrm{gyro},3\sigma}
		+
		3\operatorname{MAD}_{t+1}
		+
		4
	}
\end{equation}
where the $3\sigma$ term represents the projected gyroscope uncertainty, whereas $3\operatorname{MAD}$ provides an empirical robust margin for residual variations. The additional four-pixel margin accounts for image-boundary constraints. The gyroscope-induced pixel uncertainty is derived in Appendix

As illustrated in Fig.~\ref{fig:gyro_prediction}(c), the projected gyroscope uncertainty and historical residual statistics jointly determine the adaptive search configuration. The estimated search radius primarily guides pyramid-level selection for mature tracks, while the gyroscope angular velocity further adjusts the matching configuration. Specifically, when the search radius is smaller than 16 pixels, a single $32\times32$ patch is used for matching. When the radius is between 16 and 32 pixels, a two-level matching strategy with $32\times32$ patches is adopted to accommodate larger feature displacement while maintaining sufficient local visual information.

The refined correspondences are subsequently passed to the differentiable geometric optimization module for joint visual reprojection and gyroscope rotation optimization.

\subsection{Differentiable Visual-Gyroscope Geometric Optimization}
\label{III-C}

Given the differentiable feature correspondences obtained from the visual frontend, we formulate a joint geometric optimization framework that incorporates visual reprojection and gyroscope-derived rotational constraints. The optimized geometric states provide self-supervised learning signals through implicit differentiation.

\textbf{1) Joint Geometric Optimization:}

Let $\mathcal{X}=\{\mathbf{T}_i,\mathbf{P}_j\}$ denote the camera poses and 3D landmarks within a multi-frame optimization window, where $\mathbf{T}_i\in SE(3)$ transforms world coordinates into the $i$-th camera frame, and $\mathbf{P}_j\in\mathbb{R}^3$ denotes the $j$-th landmark in the world frame. The differentiable feature observation is expressed as
\begin{equation}
	\mathbf{q}_{ij}=f_{\theta}(I_i,j),
\end{equation}
where $f_{\theta}$ denotes the feature correspondence network parameterized by $\theta$, and $\mathbf{q}_{ij}\in\mathbb{R}^2$ is the image coordinate obtained through Differentiable Keypoint Detection (DKD) \cite{alike}.

The visual reprojection residual is defined as
\begin{equation}
	\mathbf{e}_{ij}^{v}
	=
	\mathbf{q}_{ij}
	-
	\pi\left(\mathbf{K}
	(\mathbf{R}_i\mathbf{P}_j+\mathbf{t}_i)\right),
\end{equation}
where $\mathbf{T}_i=(\mathbf{R}_i,\mathbf{t}_i)$, $\mathbf{K}$ is the camera intrinsic matrix, and $\pi(\cdot)$ denotes perspective division. The visual objective is formulated as
\begin{equation}
	E_v(\mathcal{X},\mathbf{q})
	=
	\sum_{(i,j)\in\mathcal{O}}
	\rho_v\left(
	(\mathbf{e}_{ij}^{v})^\top
	\mathbf{W}_{ij}
	\mathbf{e}_{ij}^{v}
	\right),
\end{equation}
where $\mathcal{O}$ is the set of valid feature observations, $\mathbf{W}_{ij}$ is the visual information matrix, and $\rho_v(\cdot)$ denotes a robust loss function.

Gyroscope measurements are integrated between consecutive frames to obtain the relative camera rotation $\Delta\mathbf{R}_{ij}^{g}$, as described in Section~\ref{III-B}. The corresponding relative rotation estimated from the optimized camera poses is
\begin{equation}
	\Delta\mathbf{R}_{ij}^{BA}
	=
	\mathbf{R}_j\mathbf{R}_i^\top.
\end{equation}

Accordingly, the rotational residual is defined on $SO(3)$ as
\begin{equation}
	\mathbf{e}_{ij}^{g}
	=
	\operatorname{Log}
	\left(
	(\Delta\mathbf{R}_{ij}^{g})^\top
	\Delta\mathbf{R}_{ij}^{BA}
	\right)^\vee,
\end{equation}
where $\operatorname{Log}(\cdot)$ denotes the logarithm map on $SO(3)$, and $(\cdot)^\vee$ converts a skew-symmetric matrix into its corresponding vector in $\mathbb{R}^3$.

The gyroscope objective is expressed as
\begin{equation}
	E_g(\mathcal{X})
	=
	\sum_{(i,j)\in\mathcal{G}}
	\rho_g\left(
	(\mathbf{e}_{ij}^{g})^\top
	\boldsymbol{\Sigma}_{R,ij}^{-1}
	\mathbf{e}_{ij}^{g}
	\right),
\end{equation}
where $\mathcal{G}$ denotes the set of frame pairs with available gyroscope constraints, $\boldsymbol{\Sigma}_{R,ij}$ represents the covariance of the integrated relative rotation, and $\rho_g(\cdot)$ is a robust loss function.

Combining the visual and rotational constraints, the joint geometric objective is defined as
\begin{equation}
	\mathcal{E}(\mathcal{X},\mathbf{q})
	=
	E_v(\mathcal{X},\mathbf{q})
	+
	E_g(\mathcal{X}),
\end{equation}
The optimized geometric state is obtained by
\begin{equation}
	\boxed{
		\mathcal{X}^{*}(\mathbf{q})
		=
		\underset{\mathcal{X}}{\arg\min}
		\ \mathcal{E}(\mathcal{X},\mathbf{q})
	},
\end{equation}
where $\mathbf{q}$ collects the differentiable feature observations within the optimization window.

\textbf{2) Implicit Differentiation and Self-Supervised Learning:}

To propagate geometric supervision to the feature network, the optimized state $\mathcal{X}^{*}$ is treated as an implicit function of the feature observations. At a converged local solution, the first-order optimality condition satisfies
\begin{equation}
	\nabla_{\mathcal{X}}
	\mathcal{E}(\mathcal{X}^{*},\mathbf{q})
	=
	\mathbf{0}.
\end{equation}

Differentiating this condition with respect to $\mathbf{q}$ yields
\begin{equation}
	\frac{\partial^2\mathcal{E}}{\partial\mathcal{X}^2}
	\frac{\partial\mathcal{X}^{*}}{\partial\mathbf{q}}
	+
	\frac{\partial^2\mathcal{E}}
	{\partial\mathcal{X}\partial\mathbf{q}}
	=
	\mathbf{0}.
\end{equation}

The sensitivity of the optimized geometric state to the feature observations is therefore given by
\begin{equation}
	\boxed{
		\frac{\partial\mathcal{X}^{*}}{\partial\mathbf{q}}
		=
		-
		\mathbf{H}^{-1}
		\frac{\partial^2\mathcal{E}}
		{\partial\mathcal{X}\partial\mathbf{q}}
	},
\end{equation}
where
\begin{equation}
	\mathbf{H}
	=
	\frac{\partial^2\mathcal{E}}
	{\partial\mathcal{X}^2}
\end{equation}
is the Hessian of the joint geometric objective, evaluated at the optimized state. The derivatives are computed in local state coordinates after fixing the gauge freedom. In practice, the inverse Hessian is not explicitly formed; instead, a sparse linear system is solved to obtain the implicit gradients.

Following ViBA, the geometric learning loss is defined using the visual reprojection objective evaluated at the optimized state:
\begin{equation}
	\mathcal{L}_{geo}(\theta)
	=
	E_v\left(
	\mathcal{X}^{*}(\mathbf{q}_{\theta}),
	\mathbf{q}_{\theta}
	\right),
\end{equation}
where $\mathbf{q}_{\theta}$ denotes the collection of network-generated feature observations. Although the outer geometric loss contains only visual reprojection residuals, the optimized state depends on both visual and gyroscope constraints through the inner optimization.

The total derivative of the geometric learning loss with respect to the feature observations is
\begin{equation}
	\frac{d\mathcal{L}_{geo}}{d\mathbf{q}}
	=
	\frac{\partial E_v}{\partial\mathbf{q}}
	-
	\frac{\partial E_v}{\partial\mathcal{X}^{*}}
	\mathbf{H}^{-1}
	\frac{\partial^2\mathcal{E}}
	{\partial\mathcal{X}\partial\mathbf{q}}.
\end{equation}
Since the Hessian is constructed from the joint visual-gyroscope objective, gyroscope constraints influence the geometric gradients propagated to the feature network. The corresponding network parameter gradients are obtained through
\begin{equation}
	\frac{d\mathcal{L}_{geo}}{d\theta}
	=
	\frac{d\mathcal{L}_{geo}}{d\mathbf{q}}
	\frac{\partial\mathbf{q}}{\partial\theta}.
\end{equation}

To preserve the temporal representation learning capability of ViBA, trajectory-level and descriptor-level consistency regularization are retained. The overall training loss for the correspondence network is formulated as
\begin{equation}
	\boxed{
		\mathcal{L}_{total}
		=
		\lambda_{geo}\mathcal{L}_{geo}
		+
		\lambda_t\mathcal{L}_{mrp}
		+
		\lambda_d\mathcal{L}_{dense}
	},
\end{equation}
where $\mathcal{L}_{mrp}$ measures the discrepancy between recursively propagated and directly matched feature trajectories, and $\mathcal{L}_{dense}$ enforces descriptor-level temporal consistency. The coefficients $\lambda_{geo}$, $\lambda_t$, and $\lambda_d$ control the contributions of geometric supervision, trajectory consistency, and descriptor consistency, respectively. Through the proposed formulation, gyroscope measurements constrain the geometric optimization and influence feature learning through implicit differentiation, enabling self-supervised correspondence learning without ground-truth poses or manually annotated correspondences. The corresponding loss weights and training hyperparameters are specified in Section~IV-A.

\section{EXPERIMENTS}\label{IV}

\subsection{Experimental Setup}
\label{IV-A}

\textbf{1) Datasets:}GyroViBA is trained on the SpatialVid dataset \cite{spatial} using a self-supervised learning strategy. Since synchronized gyroscope measurements are unavailable, synthetic angular velocities are derived from the relative camera rotations between consecutive frames to provide rotational priors during training. Camera poses are used exclusively to synthesize gyroscope measurements and are not used as direct supervision targets. The differentiable bundle adjustment (BA) module serves as the geometric optimization and self-supervision component during training, enabling the feature correspondence network to learn from joint visual and gyroscope constraints without ground-truth pose or correspondence annotations.

For evaluation, we employ two challenging visual--inertial datasets, UZH-FPV \cite{uzh} and VCU-RVI Motion \cite{vcu}. UZH-FPV features aggressive camera motion, characterized by rapid rotations and substantial inter-frame displacement, while VCU-RVI Motion provides additional challenging conditions for reliable feature tracking and stable trajectory estimation. To evaluate different feature frontends under a consistent state estimation framework, we integrate them into OpenVINS while keeping its backend configuration unchanged. In this evaluation setting, OpenVINS serves as the unified state estimation framework, whereas the differentiable BA module of GyroViBA is not involved in online state estimation. GyroViBA's gyroscope-guided feature prediction and rotational constraints rely exclusively on gyroscope measurements, without using accelerometer information. Together, these datasets provide complementary benchmarks for evaluating the feature tracking robustness and visual--inertial odometry performance of GyroViBA under challenging motion conditions.

\textbf{2) Evaluation Metrics:}
We evaluate visual odometry accuracy using the absolute translational error (ATE) and absolute rotational error (ARE), which measure the translational and rotational discrepancies between estimated and ground-truth trajectories, respectively. Trajectories are aligned using SE(3) without scale correction, and the root mean square error (RMSE) is reported for both metrics. We additionally report frontend processing speed in frames per second (FPS) and the number of successfully processed sequences to assess computational efficiency and tracking robustness.

For feature correspondence evaluation, we report the ground-truth inlier ratio (GT-IR) and the mean number of ground-truth inliers. Correspondences are verified using the epipolar geometry derived from the ground-truth relative camera pose, with a 1.5-pixel geometric error threshold. GT-IR is defined as the number of geometrically consistent correspondences divided by the actual number of candidate features detected in the source frame, subject to a maximum feature budget of 1024.

\textbf{3) Implementation Details:}
GyroViBA is implemented in PyTorch based on the ViBA\cite{viba} framework. The network is optimized using Adam with a learning rate of 0.0002 and a batch size of 2. The training loss weights $\lambda_{\mathrm{geo}}$, $\lambda_t$, and $\lambda_d$ are set to 1, 1, and 5, respectively. All experiments are conducted on an NVIDIA RTX 4090 GPU.

For visual odometry evaluation, we adopt OpenVINS\cite{openvins} as a unified VIO framework, integrating different feature frontends while keeping the backend state estimation and optimization settings unchanged. This configuration ensures that performance differences primarily reflect the effectiveness of the evaluated feature frontends.

\subsection{Visual Odometry Performance}
\label{IV-B}

To evaluate the effectiveness of GyroViBA, we conduct experiments on the challenging UZH-FPV and VCU-RVI Motion datasets, comparing it with representative traditional and learning-based feature frontends within the same OpenVINS framework. The quantitative results are summarized in Tables~\ref{tab:uzh} and~\ref{tab:vcu_rvi}, where the best and second-best reported results are highlighted in bold and underline, respectively.

Table~\ref{tab:uzh} presents the quantitative results on UZH-FPV, which contains challenging sequences with aggressive camera motion. Among the methods that successfully complete all six sequences, GyroViBA achieves the lowest average ATE of \textbf{0.398965} m and ARE of \textbf{0.030059} rad among all evaluated methods. Specifically, it reduces the average ATE by \textbf{15.5\%} compared with KLT (0.471949 m), the best-performing baseline in translational accuracy, and reduces the average ARE by \textbf{23.3\%} compared with ALIKED (0.039202 rad), the best-performing baseline in rotational accuracy. In terms of computational efficiency, GyroViBA operates at \textbf{52.312} FPS, comparable to SuperPoint+LightGlue (51.106 FPS), while achieving substantially lower trajectory errors. These results demonstrate that GyroViBA improves odometry accuracy under challenging camera motion without introducing substantial computational overhead.

Table~\ref{tab:vcu_rvi} presents the results on VCU-RVI Motion, which poses particularly demanding conditions for reliable feature tracking and stable trajectory estimation. Several competing methods experience tracking failures or trajectory divergence, whereas GyroViBA successfully processes all six sequences. Specifically, ORB\cite{orb}, XFeat\cite{xfeat}, ALIKED\cite{aliked}, and ZippyPoint\cite{ZippyPoint} successfully process only 1, 0, 5, and 5 sequences, respectively. Among the methods that complete all six sequences, GyroViBA achieves the lowest average ATE of \textbf{0.1879} m and ARE of \textbf{0.0937} rad, reducing these errors by \textbf{39.2\%} and \textbf{23.1\%}, respectively, compared with KLT (0.3089 m and 0.1218 rad). Furthermore, GyroViBA maintains a frontend processing speed of \textbf{49.71} FPS, demonstrating its ability to achieve accurate and robust motion estimation with competitive computational efficiency.

\begin{figure}[t]
	\centering
	\subfloat[UZH-FPV OF3 sequence.]{
		\includegraphics[width=0.48\textwidth]{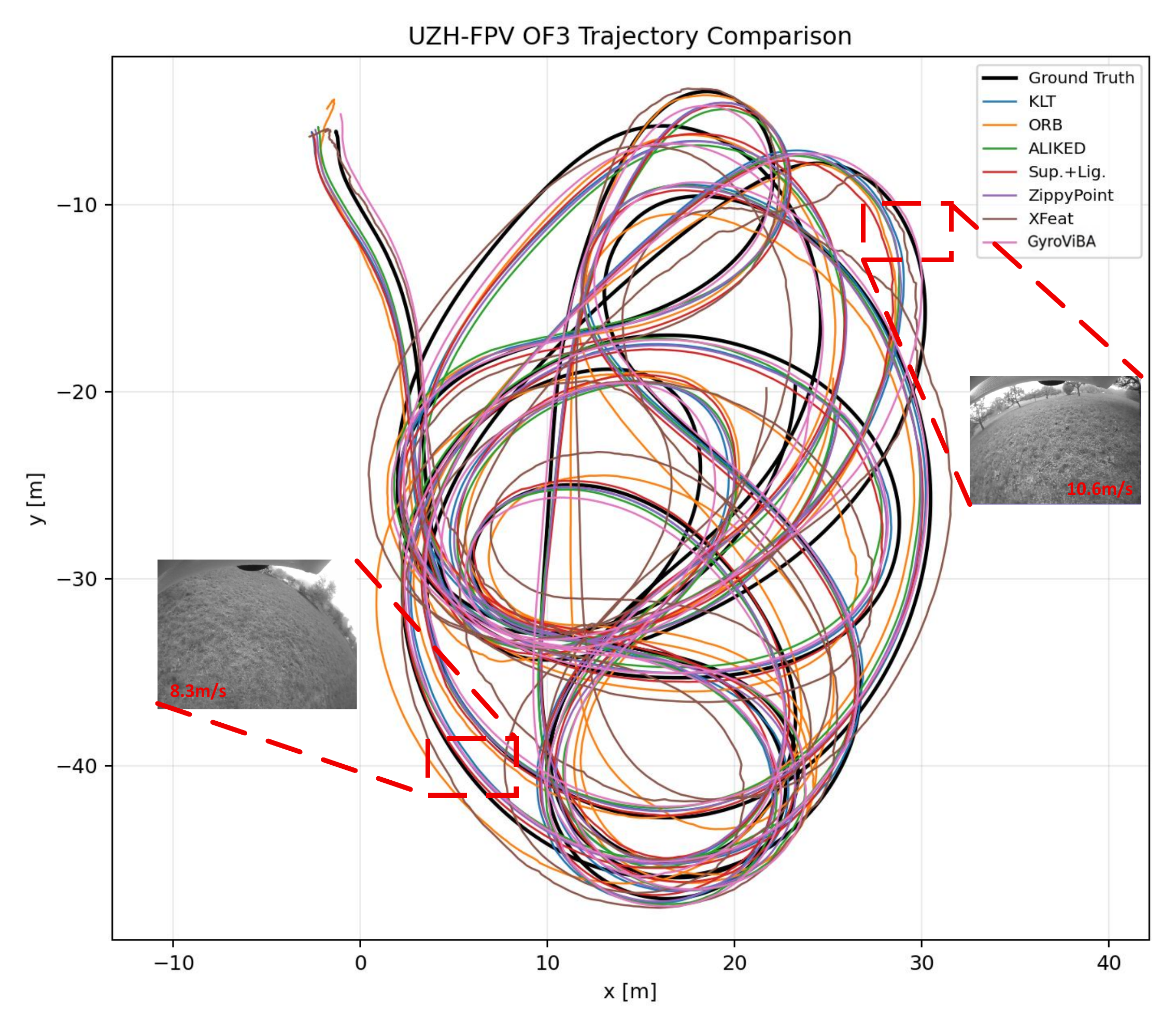}
		\label{fig:uzh_traj}
	}
	\hfill
	\subfloat[VCU-RVI Motion3 dataset.]{
		\includegraphics[width=0.48\textwidth]{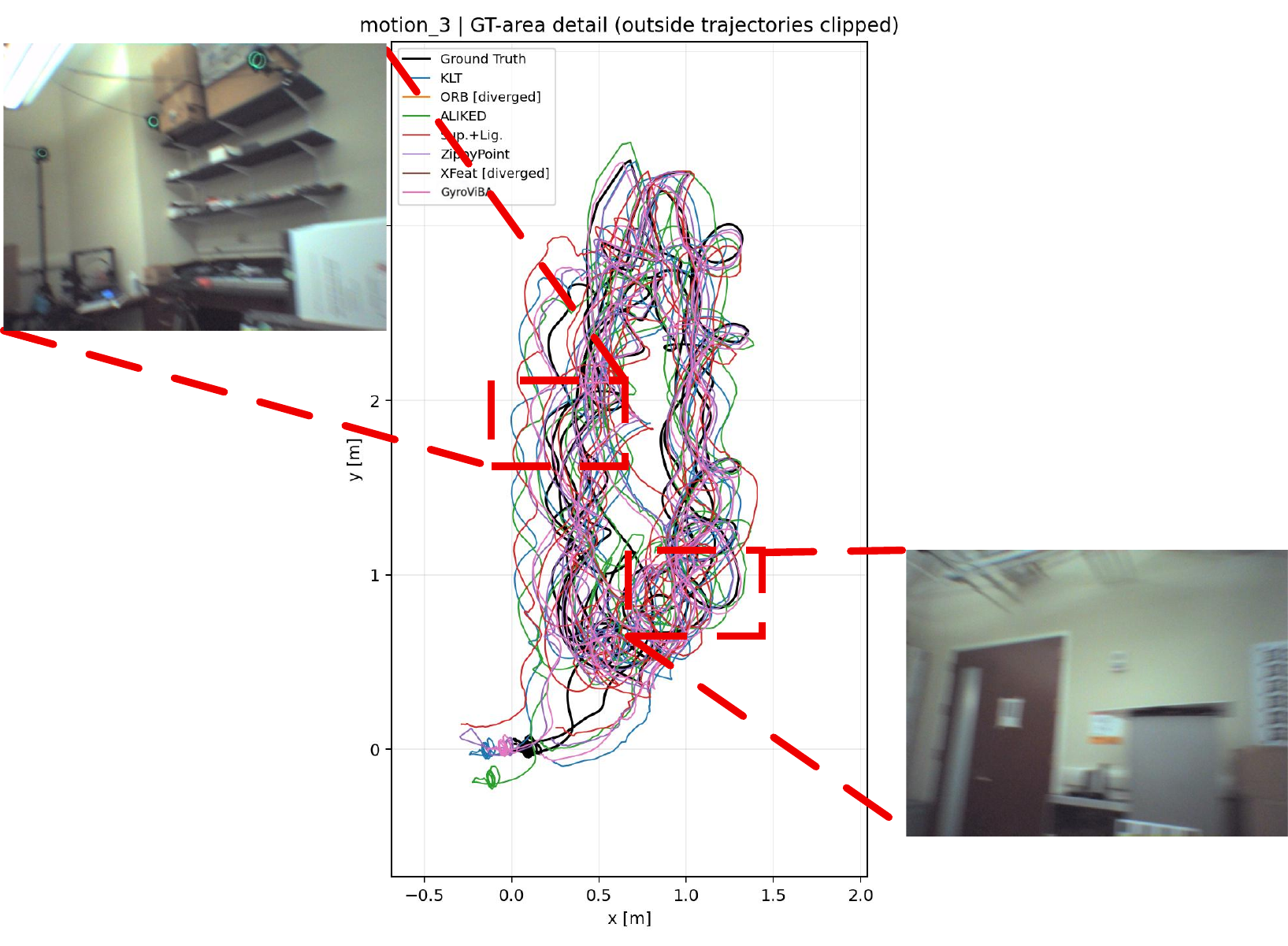}
		\label{fig:vuc_rvi_traj}
	}
	\caption{Qualitative trajectory comparisons of different methods on (a) UZH-FPV OF3 and (b) VCU-RVI motion3.}
	\label{fig:trajectory_comparison}
\end{figure}

Representative trajectory comparisons on UZH-FPV OF3 and VCU-RVI Motion 3 are presented in Fig.~\ref{fig:trajectory_comparison}. Together with the quantitative results, these comparisons demonstrate that the proposed gyroscope-guided feature correspondence improves the accuracy and robustness of visual-inertial odometry under challenging camera motion. The consistent performance across both datasets further supports the generalization capability of GyroViBA across different motion conditions.

\begin{table*}[t]
	\centering
	\caption{Absolute pose error and frontend processing speed on the UZH-FPV
		dataset. $t_{\mathrm{abs}}$ denotes the absolute translational error
		(ATE RMSE, in metres), and $r_{\mathrm{abs}}$ denotes the absolute
		rotational error (ARE RMSE, in radians). Trajectories are aligned using
		SE(3) without scale correction. Lower pose errors indicate better accuracy,
		whereas higher FPS indicates faster frontend processing.}
	\label{tab:uzh}
	\resizebox{\textwidth}{!}{
		\begin{tabular}{cccccccccccccccc}
			\toprule
			
			\multirow{2}{*}{Method}
			& \multicolumn{2}{c}{IF6}
			& \multicolumn{2}{c}{IF7}
			& \multicolumn{2}{c}{IF9}
			& \multicolumn{2}{c}{OF1}
			& \multicolumn{2}{c}{OF3}
			& \multicolumn{2}{c}{OF5}
			& \multicolumn{2}{c}{Avg.}
			& \multirow{2}{*}{Avg. FPS}
			\\
			
			\cmidrule(lr){2-3}
			\cmidrule(lr){4-5}
			\cmidrule(lr){6-7}
			\cmidrule(lr){8-9}
			\cmidrule(lr){10-11}
			\cmidrule(lr){12-13}
			\cmidrule(lr){14-15}
			
			& $t_{\mathrm{abs}}$ & $r_{\mathrm{abs}}$
			& $t_{\mathrm{abs}}$ & $r_{\mathrm{abs}}$
			& $t_{\mathrm{abs}}$ & $r_{\mathrm{abs}}$
			& $t_{\mathrm{abs}}$ & $r_{\mathrm{abs}}$
			& $t_{\mathrm{abs}}$ & $r_{\mathrm{abs}}$
			& $t_{\mathrm{abs}}$ & $r_{\mathrm{abs}}$
			& $t_{\mathrm{abs}}$ & $r_{\mathrm{abs}}$
			&
			\\
			
			\midrule
			
			\multicolumn{16}{l}{\textbf{Traditional Frontends}}
			\\
			
			\hspace{5mm}KLT\cite{klt}
			&\textbf{0.2210}&\textbf{0.0307}
			&\underline{0.3734}&0.0956
			&0.3832&0.0197
			&\textbf{0.5484}&\underline{0.0237}
			&\underline{1.0868}&0.0610
			&0.2189&\underline{0.0123}
			&\underline{0.4719}&0.0405
			&585.17
			\\
			
			\hspace{5mm}ORB\cite{orb}
			&\multicolumn{2}{c}{/}
			&0.6007&0.1205
			&0.7034&0.0724
			&1.1985&0.0501
			&1.7925&0.0699
			&2.2094&0.0846
			&1.3009&0.0795
			&295.86
			\\
			
			\midrule
			
			\multicolumn{16}{l}{\textbf{Learned Frontends}}
			\\
			
			\hspace{5mm}XFeat\cite{xfeat}
			&\multicolumn{2}{c}{/}
			&\multicolumn{2}{c}{/}
			&\multicolumn{2}{c}{/}
			&\multicolumn{2}{c}{/}
			&2.0886&0.0891
			&\multicolumn{2}{c}{/}
			&2.0886&0.0891
			&\textbf{63.35}
			\\
			
			\hspace{5mm}ALIKED\cite{aliked}
			&0.3336&0.0339
			&0.4573&\underline{0.0947}
			&\underline{0.3179}&\underline{0.0171}
			&\underline{0.5759}&0.0302
			&1.1639&\underline{0.0467}
			&\textbf{0.1766}&0.0126
			&0.5042&\underline{0.0392}
			&35.64
			\\
			
			\hspace{5mm}Sup.+Lig.\cite{superpoint,lightglue}
			&\multicolumn{2}{c}{/}
			&0.4657&0.0994
			&0.8492&0.0609
			&0.8754&0.0369
			&1.1385&0.0553
			&0.3297&0.0124
			&0.7317&0.0530
			&51.11
			\\
			
			\hspace{5mm}ZippyPoint\cite{ZippyPoint}
			&0.2607&\underline{0.0317}
			&0.4143&0.1007
			&0.4340&0.0342
			&0.7141&0.0340
			&1.1374&0.0551
			&0.2715&0.0140
			&0.5387&0.0450
			&12.85
			\\
			
			\hspace{5mm}\textbf{GyroViBA}
			&\underline{0.2405}&0.0321
			&\textbf{0.2808}&\textbf{0.0925}
			&\textbf{0.1932}&\textbf{0.0156}
			&0.6361&\textbf{0.0127}
			&\textbf{0.8344}&\textbf{0.0162}
			&\underline{0.2089}&\textbf{0.0111}
			&\textbf{0.3990}&\textbf{0.0301}
			&\underline{52.31}
			\\
			
			\bottomrule
		\end{tabular}
	}
	
	\vspace{1mm}
	\begin{minipage}{\textwidth}
		\footnotesize
		\textit{Note:} Valid sequences: KLT 6/6, ORB 5/6, XFeat 1/6,
		ALIKED 6/6, SuperPoint+LightGlue 5/6,
		ZippyPoint 6/6, and GyroViBA 6/6. $t_{\mathrm{abs}}$ and $r_{\mathrm{abs}}$ denote
		the translational ATE RMSE (m) and rotational ARE RMSE (rad),
		respectively. IF and OF denote the indoor-forward and
		outdoor-forward sequences, respectively. ``/'' indicates
		unsuccessful execution or trajectory divergence. Avg. FPS
		represents the average frontend processing speed over
		successfully processed sequences. 
	\end{minipage}
\end{table*}


\begin{table*}[t]
	\centering
	\caption{Visual odometry performance on the VCU-RVI Motion dataset.
		ATE and ARE are reported in meters and radians, respectively.
		Trajectories are aligned using SE(3) without scale correction.
		Averages are computed over successfully processed sequences.}
	\label{tab:vcu_rvi}
	
	\resizebox{\textwidth}{!}{%
		\begin{tabular}{l*{15}{c}}
			\toprule
			
			\multirow{2}{*}{Method}
			& \multicolumn{2}{c}{Motion 1}
			& \multicolumn{2}{c}{Motion 2}
			& \multicolumn{2}{c}{Motion 3}
			& \multicolumn{2}{c}{Motion 4}
			& \multicolumn{2}{c}{Motion 5}
			& \multicolumn{2}{c}{Motion 6}
			& \multicolumn{2}{c}{Avg.}
			& \multirow{2}{*}{Avg. FPS$^{\dagger}$}
			\\
			
			\cmidrule(lr){2-3}
			\cmidrule(lr){4-5}
			\cmidrule(lr){6-7}
			\cmidrule(lr){8-9}
			\cmidrule(lr){10-11}
			\cmidrule(lr){12-13}
			\cmidrule(lr){14-15}
			
			& $t_{\mathrm{abs}}$ & $r_{\mathrm{abs}}$
			& $t_{\mathrm{abs}}$ & $r_{\mathrm{abs}}$
			& $t_{\mathrm{abs}}$ & $r_{\mathrm{abs}}$
			& $t_{\mathrm{abs}}$ & $r_{\mathrm{abs}}$
			& $t_{\mathrm{abs}}$ & $r_{\mathrm{abs}}$
			& $t_{\mathrm{abs}}$ & $r_{\mathrm{abs}}$
			& $t_{\mathrm{abs}}$ & $r_{\mathrm{abs}}$
			&
			\\
			
			\midrule
			
			
			\multicolumn{16}{l}{\textbf{Traditional Frontends}}
			\\
			
			\hspace{5mm}KLT
			& 0.7701 & 0.2656
			& \textbf{0.2122} & \textbf{0.1266}
			& 0.2232 & \underline{0.0803}
			& 0.1748 & 0.0452
			& 0.2253 & 0.1040
			& 0.2475 & 0.1091
			& 0.3089 & \underline{0.1218}
			& 320.02
			\\
			
			\hspace{5mm}ORB
			& 0.6438 & \underline{0.1397}
			& / & /
			& / & /
			& / & /
			& / & /
			& / & /
			& 0.6438 & 0.1397
			& 319.92
			\\
			
			\midrule
			
			
			\multicolumn{16}{l}{\textbf{Learned Frontends}}
			\\
			
			\hspace{5mm}XFeat
			& / & /
			& / & /
			& / & /
			& / & /
			& / & /
			& / & /
			& / & /
			& \textbf{57.90}
			\\
			
			\hspace{5mm}ALIKED
			& \textbf{0.2646} & 0.1422
			& / & /
			& 0.2250 & \textbf{0.0786}
			& \textbf{0.0992} & \underline{0.0293}
			& 0.5994 & 0.3074
			& 0.2830 & 0.0891
			& 0.2942 & 0.1293
			& 47.73
			\\
			
			\hspace{5mm}Sup.+Lig.
			& \underline{0.3863} & 0.1416
			& 0.4010 & \underline{0.1292}
			& 0.2373 & 0.1620
			& 0.1347 & 0.0381
			& 0.4719 & 0.1733
			& 0.3208 & 0.1259
			& 0.3253 & 0.1283
			& 38.67
			\\
			
			\hspace{5mm}ZippyPoint
			& 0.6403 & 0.3325
			& / & /
			& \underline{0.1553} & 0.1113
			& 0.1841 & 0.0664
			& \underline{0.1859} & \underline{0.0948}
			& \textbf{0.1057} & \textbf{0.0591}
			& \underline{0.2543} & 0.1328
			& 10.36
			\\
			
			\hspace{5mm}\textbf{GyroViBA}
			& \underline{0.3324} & \textbf{0.1134}
			& \underline{0.2556} & 0.2325
			& \textbf{0.1509} & 0.0711
			& \underline{0.1090} & \textbf{0.0232}
			& \textbf{0.1530} & \textbf{0.0531}
			& \underline{0.1263} & \underline{0.0690}
			& \textbf{0.1879} & \textbf{0.0937}
			& \underline{49.71}
			\\
			
			\bottomrule
		\end{tabular}%
	}
	
	\vspace{1mm}
	\parbox{\textwidth}{%
		\footnotesize
		Valid sequences: KLT 6/6, ORB 1/6, XFeat 0/6, ALIKED 5/6,
		Sup.+Lig. 6/6, ZippyPoint 5/6, and GyroViBA 6/6.
		Averages over different valid subsets do not constitute
		a full-six-sequence ranking.
		Errors are evaluated over each method's available output interval;
		initialization intervals are not assigned zero error.
	}
	
\end{table*}

\begin{table*}[htbp]
	\centering
	\caption{Ground-truth-verified feature correspondence performance under aggressive camera motion on UZH-FPV. Each entry reports mean GT-IR (\%) / mean GT inliers over independently initialized adjacent frame pairs common to all methods, where GT-IR is the number of correspondences satisfying the ground-truth relative pose divided by all source-frame candidates.}
	\label{tab:matching_results}
	\begin{tabular}{lccccccc}
		\toprule
		Method & IF6 & IF7 & IF9 & OF1 & OF3 & OF5 & Average \\
		\midrule
		KLT & 52.4 / 479.6 & \textbf{78.6} / 413.3 & 62.4 / 569.8 & 80.1 / 621.9 & \textbf{67.3} / 489.0 & 65.7 / 472.7 & 67.75 / 507.7 \\
		ALIKED & 47.6 / 487.6 & 58.6 / 600.0 & 68.8 / 704.3 & 70.7 / 719.8 & 45.1 / 458.7 & 45.0 / 456.2 & 55.97 / 571.1 \\
		XFeat & 31.3 / 320.5 & 36.8 / 376.8 & 42.2 / 432.2 & 47.3 / 479.1 & 37.9 / 383.7 & 35.7 / 359.1 & 38.53 / 391.9 \\
		SuperPoint+LightGlue & 47.0 / 383.3 & 51.0 / 417.4 & 59.6 / 531.3 & 61.2 / 301.5 & 49.7 / 301.4 & 49.4 / 261.3 & 52.98 / 366.0 \\
		ZippyPoint & 32.4 / 237.6 & 36.8 / 269.2 & 41.1 / 298.9 & 52.4 / 356.2 & 47.6 / 346.8 & 43.1 / 308.4 & 42.23 / 302.8 \\
		\textbf{GyroViBA} & \textbf{74.1} / \textbf{540.8} & 71.7 / \textbf{712.4} & \textbf{79.8} / \textbf{799.2} & \textbf{83.0} / \textbf{815.9} & 65.5 / \textbf{653.6} & \textbf{75.7} / \textbf{671.2} & \textbf{74.97} / \textbf{698.9} \\
		\bottomrule
	\end{tabular}
\end{table*}

\begin{figure}
	\centering
	{\includegraphics[width=0.9\linewidth]{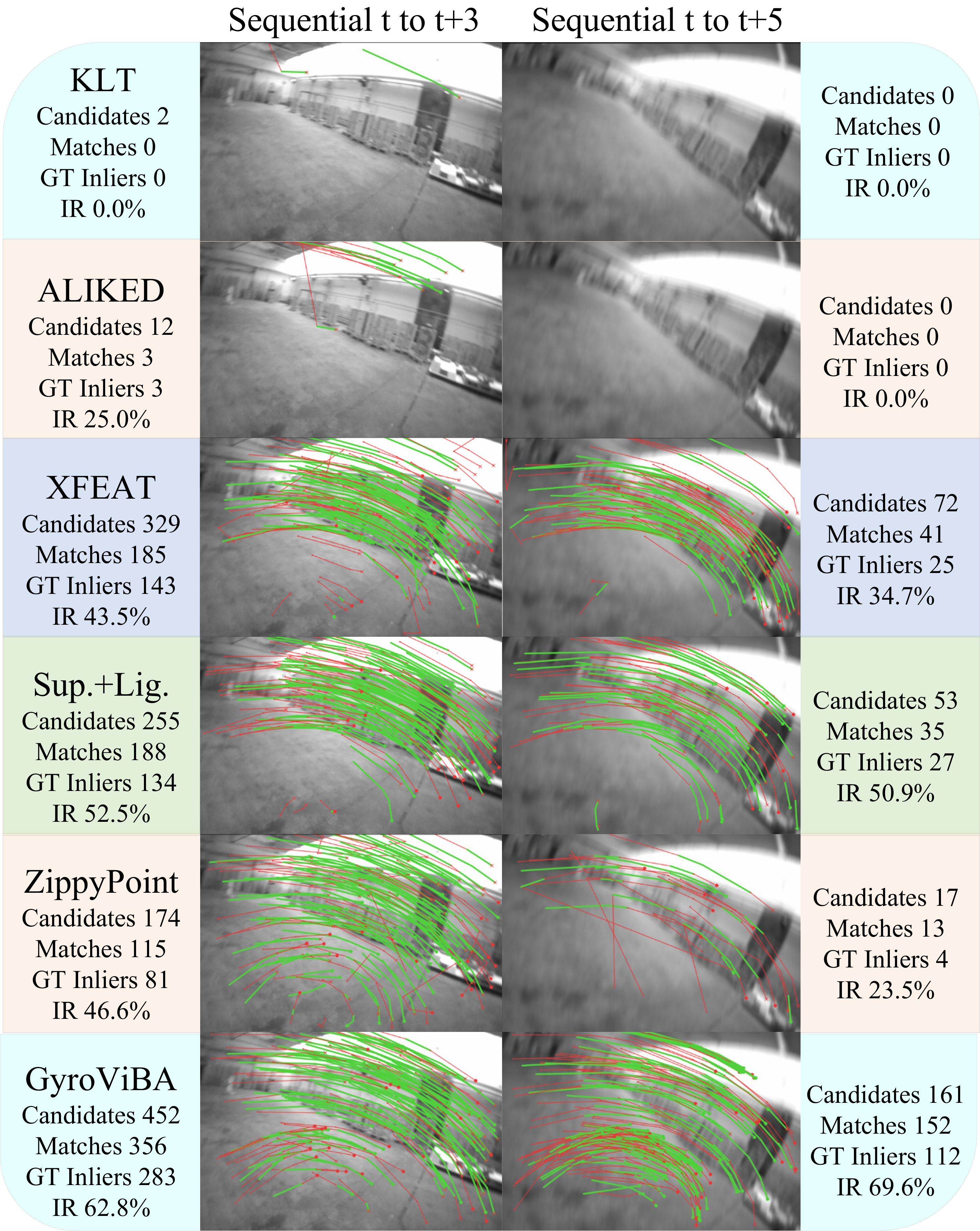}}
	\caption{Qualitative comparison of sequential feature-track propagation under moderate and aggressive camera motion. The left and right columns show feature propagation from frame $t$ to frame $t+3$ and from frame $t$ to frame $t+5$, respectively. Green and red segments indicate correspondences that satisfy and violate the ground-truth epipolar geometry constraint, respectively, based on a 1.5-pixel threshold.}
	\label{fig:corr_traj}
\end{figure}
\subsection{Feature Correspondence under Aggressive Motion}
\label{IV-C}

To evaluate the correspondence robustness of GyroViBA under challenging camera motion, we conduct both quantitative and qualitative evaluations on the UZH-FPV dataset, comparing it with KLT, ALIKED, XFeat, SuperPoint+LightGlue, and ZippyPoint.

For the quantitative evaluation, we independently initialize feature detection and matching for each adjacent frame pair across six sequences. All methods are evaluated under a common maximum feature budget of 1024, meaning that no more than 1024 candidate features are used in each source frame. We report the ground-truth inlier ratio (GT-IR) and the number of ground-truth inliers (GT Inliers). Specifically, a matched correspondence is considered a GT inlier if it satisfies the epipolar geometry constraint derived from the ground-truth relative pose, with a pixel-level geometric error below 1.5 pixels. GT-IR is calculated as the number of GT inliers divided by the actual number of candidate features in the source frame. We first calculate the corresponding metrics for each sequence and then report their average across the six sequences. The quantitative results are summarized in Table~\ref{tab:matching_results}.

As shown in Table~\ref{tab:matching_results}, GyroViBA achieves the highest average GT-IR of 74.97\% and the largest average number of GT inliers, 698.9. Compared with KLT, which achieves the highest average GT-IR among the baseline methods (67.75\%), GyroViBA improves the ratio by 7.22 percentage points while providing 191.2 more GT inliers on average. Compared with ALIKED, which achieves the highest average GT-inlier count among the baseline methods (571.1), GyroViBA provides 127.8 additional GT inliers. Across individual sequences, GyroViBA achieves the highest GT-IR on IF6, IF9, OF1, and OF5, while KLT performs better on IF7 and OF3. Notably, GyroViBA obtains the largest number of GT inliers on all six sequences. These results demonstrate that gyroscope-guided prediction improves both the reliability and quantity of geometrically consistent correspondences, providing richer visual measurements for subsequent geometric optimization.

In addition to the quantitative evaluation, Fig.~\ref{fig:corr_traj} presents a qualitative comparison of continuous feature-track propagation under different motion conditions. Unlike the independently initialized frame pairs used in the quantitative evaluation, this experiment evaluates feature persistence over consecutive frames. For each method, 1024 feature points are initialized in the first frame, and the resulting tracks are propagated through subsequent adjacent frames without replenishing lost features. The left and right columns illustrate propagation from frame $t$ to frame $t+3$ under moderate camera motion and from frame $t$ to frame $t+5$ under aggressive camera motion with severe motion blur in the original images, respectively.

In this visualization, \emph{Candidates} denotes the number of feature points retained from the preceding frame and available for matching with the current frame, while \emph{Matches} denotes the number of successfully established correspondences between the two frames. Among these matches, \emph{GT Inliers} counts those satisfying the epipolar geometry constraint derived from the ground-truth relative pose, using the same 1.5-pixel threshold. The corresponding inlier ratio (IR) is calculated as the number of GT inliers divided by the number of candidates. Green and red trajectory segments represent GT inliers and outliers, respectively.

Under moderate camera motion, KLT and ALIKED retain only 2 and 12 candidate features, respectively, on the final transition, yielding 0 and 3 GT inliers. In contrast, GyroViBA retains 452 candidates and establishes 356 matches, including 283 GT inliers, achieving an IR of 62.6\%. Its propagated trajectories also exhibit broader spatial coverage. Under aggressive camera motion and severe motion blur, KLT and ALIKED fail to retain any candidate features for the final transition. XFeat, SuperPoint+LightGlue, and ZippyPoint retain some correspondences but obtain only 25, 27, and 4 GT inliers, respectively. By comparison, GyroViBA retains 161 candidates and establishes 152 matches, including 112 GT inliers, corresponding to an IR of 69.6\%. These qualitative results illustrate the advantage of gyroscope-guided prediction in maintaining feature-track continuity and preserving geometrically consistent correspondences, particularly under large inter-frame displacement and severe motion blur.

\subsection{Ablation Studies}
\label{IV-D}

To investigate the individual and complementary contributions of gyroscope-assisted feature prediction and rotation-constrained training, we conduct a two-factor ablation study on self-collected GoPro sequences. Four configurations are evaluated: 1) \emph{ViBA}, using the visual-only BA checkpoint without gyroscope-assisted prediction; 2) \emph{Rotation Constraint}, incorporating the gyroscope rotation constraint during training without gyro prediction at inference; 3) \emph{Gyro Prediction}, introducing gyroscope-assisted feature prediction while retaining the visual-only checkpoint; and 4) \emph{Full GyroViBA}, combining both components.

The evaluation comprises 20 fixed tracking windows, including four from GoPro-A and 16 from GoPro-B. Each window contains 30 frames, with 1024 feature points initialized in the first frame. All configurations share identical initial feature coordinates and frame ranges, and features are propagated without replenishment for 29 consecutive steps. Since ground-truth poses are unavailable, we evaluate tracking reliability using forward--backward (FB) consistency. The FB error is defined as
\begin{equation}
	e_i^{\mathrm{FB}} =
	\left\|
	\mathbf{p}_{i,t}^{\mathrm{init}}
	-
	\mathbf{p}_{i,t}^{\mathrm{back}}
	\right\|_2,
\end{equation}
where a feature is considered consistent if its FB error is within 3 pixels. We report the FB consistency ratio, median FB error, and 75th-percentile FB error. Additionally, propagation steps are ranked by their integrated inter-frame rotation, with the highest one-third selected as the high-angular-motion group.

\begin{figure}
	\centering
	{\includegraphics[width=0.9\linewidth]{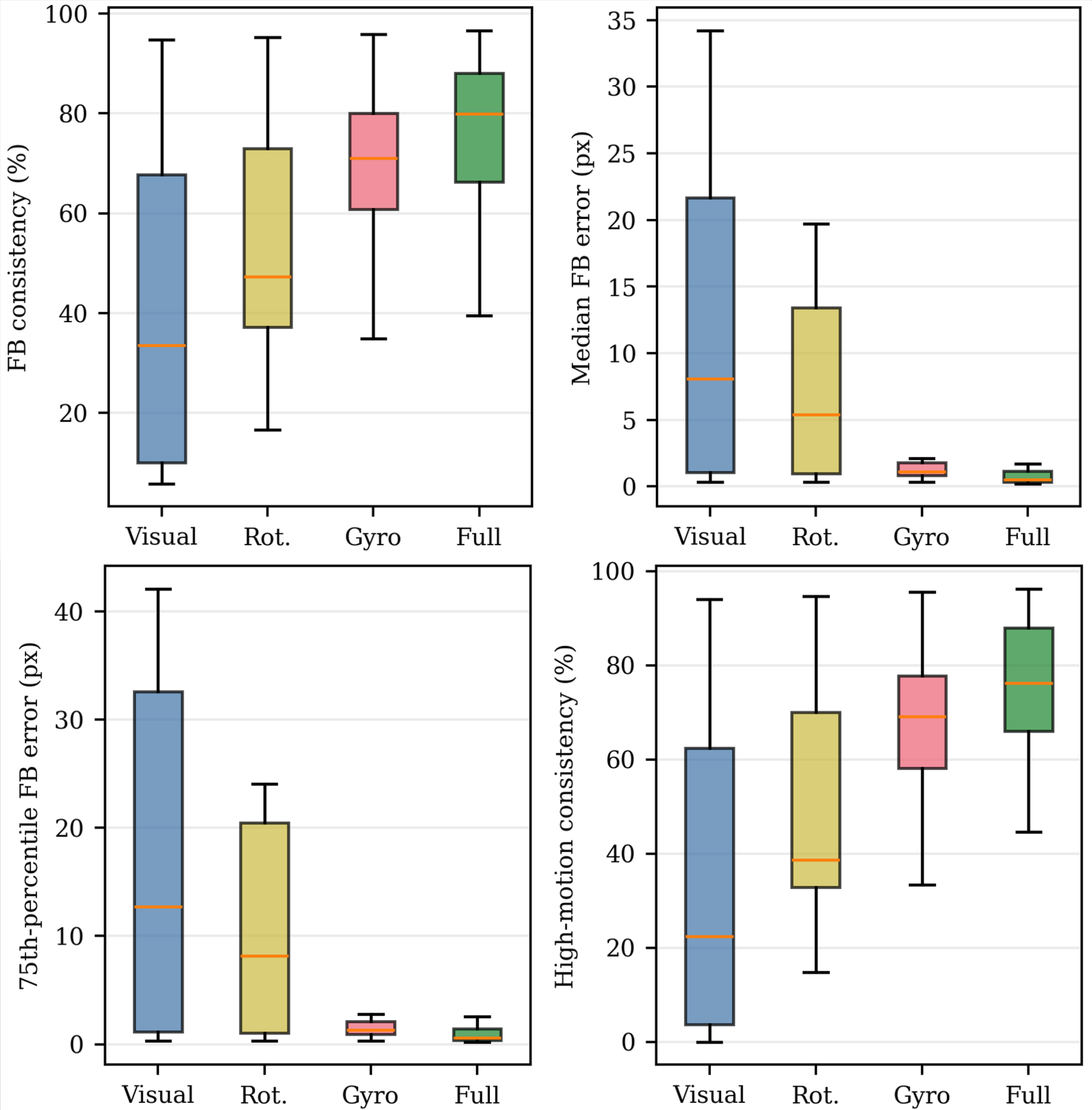}}
	\caption{Distribution of feature tracking consistency and FB errors across 20 GoPro tracking windows. The four configurations isolate and combine the effects of rotation-constrained training and gyroscope-assisted feature prediction.}
	\label{fig:gopro_ablation}
\end{figure}

Fig.~\ref{fig:gopro_ablation} illustrates the distributions of the tracking metrics across the four configurations. Compared with ViBA, Rotation Constraint improves FB consistency and reduces tracking errors, indicating that rotation-aware geometric learning benefits feature representation. Gyro Prediction produces a more substantial improvement, increasing the mean FB consistency ratio from 40.82\% to 68.83\% and reducing the median FB error from 8.06 to 1.08 pixels. Full GyroViBA achieves the best overall performance, reaching a consistency ratio of 76.67\%, with a median FB error of 0.52 pixels and a 75th-percentile error of 1.04 pixels. These results demonstrate the complementary contributions of rotation-constrained training and gyroscope-assisted prediction.

The benefits are more pronounced under high angular motion. The FB consistency ratio decreases to 34.25\% for ViBA, while Gyro Prediction improves it to 67.20\%. Full GyroViBA further increases the ratio to 74.85\%, outperforming ViBA and Gyro Prediction by 40.60 and 7.65 percentage points, respectively. Overall, the results demonstrate that gyroscope-assisted prediction provides effective motion guidance during feature tracking, while rotation-constrained training further improves tracking consistency, with their combination achieving the strongest robustness under aggressive camera motion.

\begin{table}[t]
	\centering
	\caption{Feature-tracking ablation on GoPro sequences.}
	\label{tab:gopro_ablation}
	\footnotesize
	\setlength{\tabcolsep}{3pt}
	\renewcommand{\arraystretch}{1.15}
	\begin{tabular}{lcccc}
		\toprule
		Variant & FB Cons. (\%) & Median (px) & P75 (px) & High-Motion (\%) \\
		\midrule
		ViBA & 40.82 & 8.06 & 17.32 & 34.25 \\
		+ Rot. Constraint & 53.42 & 5.37 & 10.38 & 49.07 \\
		+ Gyro Prediction & 68.83 & 1.08 & 1.90 & 67.20 \\
		Full GyroViBA & \textbf{76.67} & \textbf{0.52} & \textbf{1.04} & \textbf{74.85} \\
		\bottomrule
	\end{tabular}
\end{table}

\section{Conclusion}\label{V}

In this paper, we proposed GyroViBA, a gyroscope-guided self-supervised visual odometry framework that integrates motion-informed feature correspondence with differentiable geometric optimization. In the frontend, gyroscope-derived rotational priors are used to predict feature locations, while historical prediction--refinement residuals and propagated rotation uncertainty guide adaptive visual matching. In the backend, visual reprojection and gyroscope relative rotation constraints are jointly optimized through differentiable bundle adjustment, enabling geometric information to supervise feature learning via implicit differentiation without requiring ground-truth poses or correspondence annotations.

Extensive experiments on UZH-FPV and VCU-RVI Motion demonstrate the effectiveness of the proposed framework under challenging camera motion. Integrated into OpenVINS with its backend configuration unchanged, GyroViBA achieves improved trajectory accuracy and tracking robustness while maintaining competitive computational efficiency. On UZH-FPV, it reduces the average ATE and ARE by 15.5\% and 23.3\%, respectively, compared with the strongest baselines. On VCU-RVI Motion, it successfully processes all six sequences and achieves further improvements in trajectory accuracy over competing methods. Additional correspondence evaluations and GoPro ablation studies confirm the effectiveness of gyroscope-guided prediction and rotation-constrained training, as well as their complementary contributions to feature tracking robustness, particularly under rapid rotation and severe motion blur.

Future work will investigate the integration of more comprehensive inertial uncertainty modeling and adaptive motion compensation to further improve robustness under challenging sensing conditions and diverse real-world environments.

\appendices
\section{Propagation of Gyroscope Uncertainty to the Image Plane}
\label{app:gyro_covariance}

This appendix derives the propagation of gyroscope measurement uncertainty to image-space feature localization uncertainty. The derivation consists of two stages: rotation covariance propagation during gyroscope integration and subsequent covariance propagation through the camera projection model. The resulting pixel covariance is used to determine the gyroscope-induced search radius.

\subsection{Gyroscope Measurement Model and Rotation Covariance}

The gyroscope measurement model is expressed as
A
\begin{equation}
	\boldsymbol{\omega}_{m,k}
	=A
	\boldsymbol{\omega}_k
	+
	\mathbf{b}_g
	+
	\mathbf{n}_{g,k},
\end{equation}
where $\boldsymbol{\omega}_{m,k}$, $\boldsymbol{\omega}_k$, and $\mathbf{b}_g$ denote the measured angular velocity, true angular velocity, and gyroscope bias, respectively. The measurement noise is assumed to follow a zero-mean Gaussian distribution:

\begin{equation}
	\mathbf{n}_{g,k}
	\sim
	\mathcal{N}(\mathbf{0},\mathbf{Q}_{g,k}).
\end{equation}

Here, $\mathbf{Q}_{g,k}$ denotes the discrete-time angular velocity noise covariance.

After bias compensation, the nominal relative rotation is propagated as

\begin{equation}
	\hat{\mathbf{R}}_{k+1}
	=
	\hat{\mathbf{R}}_k
	\operatorname{Exp}
	\left(
	\boldsymbol{\phi}_k^\wedge
	\right),
\end{equation}
where

\begin{equation}
	\boldsymbol{\phi}_k
	=
	(\boldsymbol{\omega}_{m,k}
	-
	\hat{\mathbf{b}}_g)\Delta t_k,
\end{equation}
and $\operatorname{Exp}(\cdot)$ denotes the exponential map from the Lie algebra $\mathfrak{so}(3)$ to the rotation group $SO(3)$.

To characterize the uncertainty of the estimated rotation, a right-multiplicative perturbation is introduced:

\begin{equation}
	\mathbf{R}_k
	=
	\hat{\mathbf{R}}_k
	\operatorname{Exp}
	\left(
	\delta\boldsymbol{\theta}_k^\wedge
	\right),
\end{equation}
where $\delta\boldsymbol{\theta}_k\in\mathbb{R}^3$ represents the small rotational error in the local tangent space. Under the first-order approximation, the rotational error propagation can be expressed as

\begin{equation}
	\delta\boldsymbol{\theta}_{k+1}
	\approx
	\mathbf{F}_k
	\delta\boldsymbol{\theta}_k
	+
	\mathbf{G}_k
	\mathbf{n}_{g,k},
\end{equation}
where the error-state transition matrix and noise Jacobian are given by

\begin{equation}
	\mathbf{F}_k
	=
	\operatorname{Exp}
	\left(
	-\boldsymbol{\phi}_k^\wedge
	\right),
\end{equation}

\begin{equation}
	\mathbf{G}_k
	=
	-\mathbf{J}_r(\boldsymbol{\phi}_k)\Delta t_k.
\end{equation}

Here, $\mathbf{J}_r(\cdot)$ denotes the right Jacobian of $SO(3)$, which is defined as

\begin{equation}
	\mathbf{J}_r(\boldsymbol{\phi})
	=
	\mathbf{I}
	-
	\frac{1-\cos\theta}{\theta^2}
	\boldsymbol{\phi}^\wedge
	+
	\frac{\theta-\sin\theta}{\theta^3}
	(\boldsymbol{\phi}^\wedge)^2,
\end{equation}
with $\theta=\|\boldsymbol{\phi}\|_2$. For small angular increments, it can be approximated by $\mathbf{J}_r(\boldsymbol{\phi})\approx\mathbf{I}$.

Accordingly, the rotational error covariance is recursively propagated as

\begin{equation}
	\boxed{
		\boldsymbol{\Sigma}_{R,k+1}
		=
		\mathbf{F}_k
		\boldsymbol{\Sigma}_{R,k}
		\mathbf{F}_k^\top
		+
		\mathbf{G}_k
		\mathbf{Q}_{g,k}
		\mathbf{G}_k^\top
	}
\end{equation}
where $\boldsymbol{\Sigma}_{R,k}$ denotes the covariance of the rotational perturbation $\delta\boldsymbol{\theta}_k$. Assuming independent gyroscope measurement noise, the covariance at the end of the integration interval is obtained by recursively applying the above propagation equation to all IMU measurements between two consecutive image frames.

For continuous-time white gyroscope noise with power spectral density $\mathbf{Q}_g^c$, the corresponding discrete-time covariance is $\mathbf{Q}_{g,k}=\mathbf{Q}_g^c/\Delta t_k$. In this case, the covariance propagation becomes

\begin{equation}
	\boldsymbol{\Sigma}_{R,k+1}
	=
	\mathbf{F}_k
	\boldsymbol{\Sigma}_{R,k}
	\mathbf{F}_k^\top
	+
	\mathbf{J}_r(\boldsymbol{\phi}_k)
	\mathbf{Q}_g^c
	\mathbf{J}_r(\boldsymbol{\phi}_k)^\top
	\Delta t_k.
\end{equation}

The resulting rotational perturbation is locally modeled as a Gaussian random variable:

\begin{equation}
	\delta\boldsymbol{\theta}_{t,t+1}
	\sim
	\mathcal{N}
	\left(
	\mathbf{0},
	\boldsymbol{\Sigma}_{R,t,t+1}
	\right).
\end{equation}

The covariance $\boldsymbol{\Sigma}_{R,t,t+1}$ therefore characterizes the uncertainty of the integrated relative rotation rather than the original gyroscope measurement noise.

If the covariance is propagated in the IMU coordinate system, it is transformed into the camera coordinate system using the camera--IMU extrinsic rotation. Under the adopted right-perturbation convention,

\begin{equation}
	\boldsymbol{\Sigma}_{R}^{C}
	=
	\mathbf{R}_{CI}
	\boldsymbol{\Sigma}_{R}^{I}
	\mathbf{R}_{CI}^{\top},
\end{equation}
where $\mathbf{R}_{CI}$ denotes the rotation from the IMU coordinate system to the camera coordinate system. In the following derivation, the rotational covariance is assumed to be expressed in the camera coordinate system.

\subsection{Propagation of Rotation Uncertainty to Image Coordinates}

Given a feature point $\mathbf{p}_t^i=[u_t^i,v_t^i]^\top$ in the reference image, its homogeneous coordinate is denoted by $\tilde{\mathbf{p}}_t^i$. The corresponding normalized camera coordinate is

\begin{equation}
	\mathbf{x}_t^i
	=
	\mathbf{K}^{-1}
	\tilde{\mathbf{p}}_t^i,
\end{equation}
where $\mathbf{K}$ is the camera intrinsic matrix.

Under the rotation-only motion model, the nominal transformed point is

\begin{equation}
	\mathbf{y}_{t+1}^i
	=
	\hat{\mathbf{R}}_{t,t+1}^{C}
	\mathbf{x}_t^i
	=
	\begin{bmatrix}
		y_1^i & y_2^i & y_3^i
	\end{bmatrix}^{\top}.
\end{equation}

Considering the rotational perturbation, the actual transformed point becomes

\begin{equation}
	\mathbf{y}_{t+1,\mathrm{true}}^i
	=
	\hat{\mathbf{R}}_{t,t+1}^{C}
	\operatorname{Exp}
	\left(
	\delta\boldsymbol{\theta}^{\wedge}
	\right)
	\mathbf{x}_t^i.
\end{equation}

Using the first-order approximation

\begin{equation}
	\operatorname{Exp}
	\left(
	\delta\boldsymbol{\theta}^{\wedge}
	\right)
	\approx
	\mathbf{I}
	+
	\delta\boldsymbol{\theta}^{\wedge},
\end{equation}
the perturbation of the transformed point is obtained as

\begin{equation}
	\delta\mathbf{y}_{t+1}^i
	\approx
	-
	\hat{\mathbf{R}}_{t,t+1}^{C}
	[\mathbf{x}_t^i]_{\times}
	\delta\boldsymbol{\theta},
\end{equation}
where $[\cdot]_{\times}$ denotes the skew-symmetric matrix:

\begin{equation}
	[\mathbf{x}]_{\times}
	=
	\begin{bmatrix}
		0 & -x_3 & x_2\\
		x_3 & 0 & -x_1\\
		-x_2 & x_1 & 0
	\end{bmatrix}.
\end{equation}

The perspective projection of the transformed point is

\begin{equation}
	\mathbf{p}_{t+1}^{i}
	=
	\pi
	\left(
	\mathbf{y}_{t+1}^{i}
	\right)
	=
	\begin{bmatrix}
		f_x\frac{y_1^i}{y_3^i}+c_x\\
		f_y\frac{y_2^i}{y_3^i}+c_y
	\end{bmatrix},
\end{equation}
where $f_x$, $f_y$, $c_x$, and $c_y$ are the camera intrinsic parameters.

The Jacobian of the perspective projection with respect to the transformed three-dimensional point is

\begin{equation}
	\mathbf{J}_{\pi}^{i}
	=
	\frac{\partial\pi(\mathbf{y}_{t+1}^{i})}
	{\partial\mathbf{y}_{t+1}^{i}}
	=
	\begin{bmatrix}
		\frac{f_x}{y_3^i}
		&
		0
		&
		-\frac{f_xy_1^i}{(y_3^i)^2}
		\\[6pt]
		0
		&
		\frac{f_y}{y_3^i}
		&
		-\frac{f_yy_2^i}{(y_3^i)^2}
	\end{bmatrix}.
\end{equation}

By applying the chain rule, the Jacobian of the image feature position with respect to the rotational perturbation is derived as

\begin{equation}
	\boxed{
		\mathbf{J}_{R}^{i}
		=
		-\mathbf{J}_{\pi}^{i}
		\hat{\mathbf{R}}_{t,t+1}^{C}
		[\mathbf{x}_t^i]_{\times}
	}
\end{equation}
where $\mathbf{J}_{R}^{i}\in\mathbb{R}^{2\times3}$.

Consequently, the first-order perturbation of the image feature position is

\begin{equation}
	\delta\mathbf{p}_{t+1}^{i}
	\approx
	\mathbf{J}_{R}^{i}
	\delta\boldsymbol{\theta}.
\end{equation}

According to the covariance propagation rule, the corresponding image-space covariance is obtained as

\begin{equation}
	\boxed{
		\boldsymbol{\Sigma}_{p,t+1}^{i}
		=
		\mathbf{J}_{R}^{i}
		\boldsymbol{\Sigma}_{R,t,t+1}^{C}
		(\mathbf{J}_{R}^{i})^\top
	}
\end{equation}
where $\boldsymbol{\Sigma}_{p,t+1}^{i}\in\mathbb{R}^{2\times2}$ represents the uncertainty of the gyroscope-predicted feature location in pixel coordinates. It can be written as

\begin{equation}
	\boldsymbol{\Sigma}_{p,t+1}^{i}
	=
	\begin{bmatrix}
		\sigma_{u,i}^{2}
		&
		\sigma_{uv,i}
		\\
		\sigma_{uv,i}
		&
		\sigma_{v,i}^{2}
	\end{bmatrix}.
\end{equation}

Since the projection Jacobian depends on the feature location, the resulting pixel covariance varies across image points, even when the same relative rotation covariance is used.

\subsection{Gyroscope-Induced Search Radius}

The image-space covariance describes an uncertainty ellipse centered at the gyroscope-predicted feature location. To obtain a conservative circular search region, the maximum eigenvalue of the pixel covariance is used:

\begin{equation}
	\lambda_{\max}^{i}
	=
	\lambda_{\max}
	\left(
	\boldsymbol{\Sigma}_{p,t+1}^{i}
	\right).
\end{equation}

The corresponding three-standard-deviation search radius is defined as

\begin{equation}
	\boxed{
		r_{t+1}^{i,\mathrm{gyro},3\sigma}
		=
		3\sqrt{\lambda_{\max}^{i}}
	}
\end{equation}

This radius bounds the principal-axis extent of the three-standard-deviation uncertainty ellipse and provides a conservative circular approximation for feature searching.

For the subsequent adaptive matching process, the gyroscope-induced search radius is further combined with the historical residual dispersion and the image-boundary margin. Specifically, the effective search radius is determined as

\begin{equation}
	\boxed{
		r_{t+1}^{i}
		=
		r_{t+1}^{i,\mathrm{gyro},3\sigma}
		+
		3\operatorname{MAD}_{t}
		+
		m_b
	}
\end{equation}
where $\operatorname{MAD}_{t}$ denotes the median absolute deviation of the prediction--refinement residual magnitudes obtained from the preceding frame pair, and $m_b=4$ pixels is the boundary safety margin.

The gyroscope-induced term characterizes the uncertainty of rotational prediction, whereas the MAD term accounts for the empirical dispersion of image-space residuals. Their combination provides an adaptive search range for subsequent feature tracking.


\bibliographystyle{unsrt}
\bibliography{ref}

@inproceedings{superpoint,
	title={SuperPoint: Self-Supervised Interest Point Detection and Description},
	author={DeTone, Daniel and Malisiewicz, Tomasz and Rabinovich, Andrew},
	booktitle={Proceedings of the IEEE Conference on Computer Vision and Pattern Recognition Workshops},
	pages={224--236},
	year={2018},
	doi={10.1109/CVPRW.2018.00060}
}

@INPROCEEDINGS{openvins,
	author={Geneva, Patrick and Eckenhoff, Kevin and Lee, Woosik and Yang, Yulin and Huang, Guoquan},
	booktitle={2020 IEEE International Conference on Robotics and Automation (ICRA)}, 
	title={OpenVINS: A Research Platform for Visual-Inertial Estimation}, 
	year={2020},
	volume={},
	number={},
	pages={4666-4672},
	doi={10.1109/ICRA40945.2020.9196524}}

@INPROCEEDINGS{ZippyPoint,
	author={Kanakis, Menelaos and Maurer, Simon and Spallanzani, Matteo and Chhatkuli, Ajad and Van Gool, Luc},
	booktitle={2023 IEEE/CVF Conference on Computer Vision and Pattern Recognition Workshops (CVPRW)}, 
	title={ZippyPoint: Fast Interest Point Detection, Description, and Matching through Mixed Precision Discretization}, 
	year={2023},
	volume={},
	number={},
	pages={6114-6123},
	doi={10.1109/CVPRW59228.2023.00651}}

@article{aliked,
	title={ALIKED: A Lighter Keypoint and Descriptor Extraction Network via Deformable Transformation},
	author={Zhao, Xiaoming and Wu, Xingming and Chen, Weihai and Chen, Peter C. Y. and Xu, Qingsong and Li, Zhengguo},
	journal={IEEE Transactions on Instrumentation and Measurement},
	volume={72},
	pages={1--16},
	year={2023},
	doi={10.1109/TIM.2023.3271000}
}

@ARTICLE{alike,
	author={Zhao, Xiaoming and Wu, Xingming and Miao, Jinyu and Chen, Weihai and Chen, Peter C. Y. and Li, Zhengguo},
	journal={IEEE Transactions on Multimedia}, 
	title={ALIKE: Accurate and Lightweight Keypoint Detection and Descriptor Extraction}, 
	year={2023},
	volume={25},
	number={},
	pages={3101-3112},
	doi={10.1109/TMM.2022.3155927}}

@inproceedings{superglue,
	title={SuperGlue: Learning Feature Matching with Graph Neural Networks},
	author={Sarlin, Paul-Edouard and DeTone, Daniel and Malisiewicz, Tomasz and Rabinovich, Andrew},
	booktitle={Proceedings of the IEEE/CVF Conference on Computer Vision and Pattern Recognition},
	pages={4938--4947},
	year={2020},
	doi={10.1109/CVPR42600.2020.00499}
}

@inproceedings{lightglue,
	title={LightGlue: Local Feature Matching at Light Speed},
	author={Lindenberger, Philipp and Sarlin, Paul-Edouard and Pollefeys, Marc},
	booktitle={Proceedings of the IEEE/CVF International Conference on Computer Vision},
	pages={17627--17638},
	year={2023},
	doi={10.1109/ICCV51070.2023.01616}
}

@inproceedings{gim,
	title={GIM: Learning Generalizable Image Matcher From Internet Videos},
	author={Shen, Xuelun and Cai, Zhipeng and Yin, Wei and M{\"u}ller, Matthias and Li, Zijun and Wang, Kaixuan and Chen, Xiaozhi and Wang, Cheng},
	booktitle={The Twelfth International Conference on Learning Representations},
	year={2024}
}

@inproceedings{banet,
	title={BA-Net: Dense Bundle Adjustment Network},
	author={Tang, Chengzhou and Tan, Ping},
	booktitle={International Conference on Learning Representations},
	year={2019}
}

@inproceedings{droid,
	title={DROID-SLAM: Deep Visual SLAM for Monocular, Stereo, and RGB-D Cameras},
	author={Teed, Zachary and Deng, Jia},
	booktitle={Advances in Neural Information Processing Systems},
	volume={34},
	year={2021}
}

@inproceedings{dpvo,
	title={Deep Patch Visual Odometry},
	author={Teed, Zachary and Lipson, Lahav and Deng, Jia},
	booktitle={Advances in Neural Information Processing Systems},
	volume={36},
	pages={39033--39051},
	year={2023},
	doi={10.52202/075280-1696}
}

@inproceedings{theseus,
	title={Theseus: A Library for Differentiable Nonlinear Optimization},
	author={Pineda, Luis and Fan, Taosha and Monge, Maurizio and Venkataraman, Shobha and Sodhi, Paloma and Chen, Ricky T. Q. and Ortiz, Joseph and DeTone, Daniel and Wang, Austin and Anderson, Stuart and Dong, Jing and Amos, Brandon and Mukadam, Mustafa},
	booktitle={Advances in Neural Information Processing Systems},
	volume={35},
	pages={3801--3818},
	year={2022},
	doi={10.52202/068431-0275}
}

@article{hwangbo2011gyro,
	title={Gyro-aided Feature Tracking for a Moving Camera: Fusion, Auto-calibration and GPU Implementation},
	author={Hwangbo, Myung and Kim, Jun-Sik and Kanade, Takeo},
	journal={The International Journal of Robotics Research},
	volume={30},
	number={14},
	pages={1755--1774},
	year={2011},
	doi={10.1177/0278364911416391}
}

@article{poling2016gyro,
	title={Enhancing Feature Tracking with Gyro Regularization},
	author={Poling, Bryan and Lerman, Gilad},
	journal={Image and Vision Computing},
	volume={50},
	pages={42--58},
	year={2016},
	doi={10.1016/j.imavis.2016.01.004}
}

@article{fastmultifeature,
	title={Fast Multi-feature Tracking Method Based on Tightly Coupled Sensors},
	author={Zhu, Yanze and Cao, Ziyu and Yang, Jianhua and Hou, Hong and Quan, Yihong},
	journal={Measurement},
	volume={221},
	pages={113528},
	year={2023},
	doi={10.1016/j.measurement.2023.113528}
}

@article{vinsmono,
	title={VINS-Mono: A Robust and Versatile Monocular Visual-Inertial State Estimator},
	author={Qin, Tong and Li, Peiliang and Shen, Shaojie},
	journal={IEEE Transactions on Robotics},
	volume={34},
	number={4},
	pages={1004--1020},
	year={2018},
	doi={10.1109/TRO.2018.2853729}
}

@article{orbslam3,
	title={ORB-SLAM3: An Accurate Open-Source Library for Visual, Visual--Inertial, and Multimap SLAM},
	author={Campos, Carlos and Elvira, Richard and Rodr{\'i}guez, Juan J. G{\'o}mez and Montiel, Jos{\'e} M. M. and Tard{\'o}s, Juan D.},
	journal={IEEE Transactions on Robotics},
	volume={37},
	number={6},
	pages={1874--1890},
	year={2021},
	doi={10.1109/TRO.2021.3075644}
}

@article{preintegration,
	title={On-Manifold Preintegration for Real-Time Visual--Inertial Odometry},
	volume={33},
	ISSN={1941-0468},
	url={http://dx.doi.org/10.1109/TRO.2016.2597321},
	DOI={10.1109/tro.2016.2597321},
	number={1},
	journal={IEEE Transactions on Robotics},
	publisher={Institute of Electrical and Electronics Engineers (IEEE)},
	author={Forster, Christian and Carlone, Luca and Dellaert, Frank and Scaramuzza, Davide},
	year={2017},
	month=Feb, pages={1–21} }

@article{sift,
	title={Distinctive Image Features from Scale-Invariant Keypoints},
	author={Lowe, David G.},
	journal={International Journal of Computer Vision},
	volume={60},
	number={2},
	pages={91--110},
	year={2004},
	doi={10.1023/B:VISI.0000029664.99615.94}
}

@inproceedings{orb,
	title={ORB: An Efficient Alternative to SIFT or SURF},
	author={Rublee, Ethan and Rabaud, Vincent and Konolige, Kurt and Bradski, Gary},
	booktitle={Proceedings of the IEEE International Conference on Computer Vision},
	pages={2564--2571},
	year={2011},
	doi={10.1109/ICCV.2011.6126544}
}

@inproceedings{xfeat,
	title={XFeat: Accelerated Features for Lightweight Image Matching},
	author={Potje, Guilherme and Cadar, Felipe and Araujo, Andr{\'e} and Martins, Renato and Nascimento, Erickson R.},
	booktitle={Proceedings of the IEEE/CVF Conference on Computer Vision and Pattern Recognition},
	pages={2682--2691},
	year={2024},
	doi={10.1109/CVPR52733.2024.00259}
}

@inproceedings{dkm,
	title={DKM: Dense Kernelized Feature Matching for Geometry Estimation},
	author={Edstedt, Johan and Athanasiadis, Ioannis and Wadenb{\"a}ck, M{\aa}rten and Felsberg, Michael},
	booktitle={Proceedings of the IEEE/CVF Conference on Computer Vision and Pattern Recognition},
	pages={17765--17775},
	year={2023},
	doi={10.1109/CVPR52729.2023.01704}
}

@inproceedings{roma,
	title={RoMa: Robust Dense Feature Matching},
	author={Edstedt, Johan and Sun, Qiyu and B{\"o}kman, Georg and Wadenb{\"a}ck, M{\aa}rten and Felsberg, Michael},
	booktitle={Proceedings of the IEEE/CVF Conference on Computer Vision and Pattern Recognition},
	pages={19790--19800},
	year={2024},
	doi={10.1109/CVPR52733.2024.01871}
}

@article{pixelgyro,
	title={A Robust Pixel-Aware Gyro-Aided KLT Feature Tracker for Large Camera Motions},
	author={Huang, Weibo and Liu, Hong},
	journal={IEEE Transactions on Instrumentation and Measurement},
	volume={71},
	pages={1--14},
	year={2022},
	doi={10.1109/TIM.2021.3129493}
}

@inproceedings{gyroflow,
	title={GyroFlow: Gyroscope-Guided Unsupervised Optical Flow Learning},
	author={Li, Haipeng and Luo, Kunming and Liu, Shuaicheng},
	booktitle={Proceedings of the IEEE/CVF International Conference on Computer Vision},
	pages={12869--12878},
	year={2021},
	doi={10.1109/ICCV48922.2021.01263}
}

@inproceedings{mambavo,
	title={MambaVO: Deep Visual Odometry Based on Sequential Matching Refinement and Training Smoothing},
	author={Wang, Shuo and Li, Wanting and Wang, Yongcai and Fan, Zhaoxin and Huang, Zhe and Cai, Xudong and Zhao, Jian and Li, Deying},
	booktitle={Proceedings of the IEEE/CVF Conference on Computer Vision and Pattern Recognition},
	pages={1252--1262},
	year={2025},
	doi={10.1109/CVPR52734.2025.00125}
}

@inproceedings{d2net,
	title={D2-Net: A Trainable CNN for Joint Description and Detection of Local Features},
	author={Dusmanu, Mihai and Rocco, Ignacio and Pajdla, Tomas and Pollefeys, Marc and Sivic, Josef and Torii, Akihiko and Sattler, Torsten},
	booktitle={Proceedings of the IEEE/CVF Conference on Computer Vision and Pattern Recognition},
	pages={8092--8101},
	year={2019}
}

@inproceedings{r2d2,
	title={R2D2: Reliable and Repeatable Detector and Descriptor},
	author={Revaud, Jerome and De Souza, Cesar and Humenberger, Martin and Weinzaepfel, Philippe},
	booktitle={Advances in Neural Information Processing Systems},
	volume={32},
	year={2019}
}

@inproceedings{disk,
	title={DISK: Learning Local Features with Policy Gradient},
	author={Tyszkiewicz, Michal and Fua, Pascal and Trulls, Eduard},
	booktitle={Advances in Neural Information Processing Systems},
	volume={33},
	year={2020}
}

@inproceedings{aslfeat,
	title={ASLFeat: Learning Local Features of Accurate Shape and Localization},
	author={Luo, Zixin and Zhou, Lei and Bai, Xuyang and Chen, Hongkai and Zhang, Jiahui and Yao, Yao and Li, Shiwei and Fang, Tian and Quan, Long},
	booktitle={Proceedings of the IEEE/CVF Conference on Computer Vision and Pattern Recognition},
	pages={6589--6598},
	year={2020}
}

@inproceedings{loftr,
	title={LoFTR: Detector-Free Local Feature Matching with Transformers},
	author={Sun, Jiaming and Shen, Zehong and Wang, Yuang and Bao, Hujun and Zhou, Xiaowei},
	booktitle={Proceedings of the IEEE/CVF Conference on Computer Vision and Pattern Recognition},
	pages={8922--8931},
	year={2021}
}

@inproceedings{efficientloftr,
	title={Efficient LoFTR: Semi-Dense Local Feature Matching with Sparse-Like Speed},
	author={Wang, Yifan and He, Xingyi and Peng, Sida and Tan, Dongli and Zhou, Xiaowei},
	booktitle={Proceedings of the IEEE/CVF Conference on Computer Vision and Pattern Recognition},
	pages={21666--21675},
	year={2024}
}

@inproceedings{omniglue,
	title={OmniGlue: Generalizable Feature Matching with Foundation Model Guidance},
	author={Jiang, Hanwen and Karpur, Arjun and Cao, Bingyi and Huang, Qixing and Araujo, Andr{\'e}},
	booktitle={Proceedings of the IEEE/CVF Conference on Computer Vision and Pattern Recognition},
	pages={19865--19875},
	year={2024}
}

@inproceedings{jamma,
	title={JamMa: Ultra-lightweight Local Feature Matching with Joint Mamba},
	author={Lu, Xiaoyong and Du, Songlin},
	booktitle={Proceedings of the IEEE/CVF Conference on Computer Vision and Pattern Recognition},
	pages={14934--14943},
	year={2025}
}

@article{klein2004fusion,
	title={Tightly Integrated Sensor Fusion for Robust Visual Tracking},
	author={Klein, Georg S. W. and Drummond, Tom W.},
	journal={Image and Vision Computing},
	volume={22},
	number={10},
	pages={769--776},
	year={2004},
	doi={10.1016/j.imavis.2004.02.007}
}

@article{jia2014gyrocalib,
	title={Online Camera-Gyroscope Autocalibration for Cell Phones},
	author={Jia, Chao and Evans, Brian L.},
	journal={IEEE Transactions on Image Processing},
	volume={23},
	number={12},
	pages={5070--5081},
	year={2014},
	doi={10.1109/TIP.2014.2360120}
}

@inproceedings{sensorguidedflow,
	title={Sensor-Guided Optical Flow},
	author={Poggi, Matteo and Aleotti, Filippo and Mattoccia, Stefano},
	booktitle={Proceedings of the IEEE/CVF International Conference on Computer Vision},
	pages={7908--7918},
	year={2021}
}

@inproceedings{droidwild,
	title={DROID-SLAM in the Wild},
	author={Li, Moyang and Zhu, Zihan and Pollefeys, Marc and Barath, Daniel},
	booktitle={Proceedings of the IEEE/CVF Conference on Computer Vision and Pattern Recognition},
	pages={36498--36508},
	year={2026}
}

@INPROCEEDINGS{uzh,
	author={Delmerico, Jeffrey and Cieslewski, Titus and Rebecq, Henri and Faessler, Matthias and Scaramuzza, Davide},
	booktitle={2019 International Conference on Robotics and Automation (ICRA)}, 
	title={Are We Ready for Autonomous Drone Racing? The UZH-FPV Drone Racing Dataset}, 
	year={2019},
	volume={},
	number={},
	pages={6713-6719},
	doi={10.1109/ICRA.2019.8793887}}

@INPROCEEDINGS{vcu,
	author={Zhang, He and Jin, Lingqiu and Ye, Cang},
	booktitle={2020 IEEE/RSJ International Conference on Intelligent Robots and Systems (IROS)}, 
	title={The VCU-RVI Benchmark: Evaluating Visual Inertial Odometry for Indoor Navigation Applications with an RGB-D Camera}, 
	year={2020},
	volume={},
	number={},
	pages={6209-6214},
	doi={10.1109/IROS45743.2020.9341713}}

@article{viba,
	title={ViBA: Implicit Bundle Adjustment with Geometric and Temporal Consistency for Robust Visual Matching},
	author={Xiao-Ji Niu and Yu-Qing Wang and Yan Wang and Hai-Liang Tang and Ti-Sheng Zhang},
	journal={ArXiv},
	year={2026},
	volume={abs/2604.03377},
	url={https://api.semanticscholar.org/CorpusID:287200188}
}

@inproceedings{klt,
	author = {Lucas, Bruce D. and Kanade, Takeo},
	title = {An iterative image registration technique with an application to stereo vision},
	year = {1981},
	publisher = {Morgan Kaufmann Publishers Inc.},
	address = {San Francisco, CA, USA},
	booktitle = {Proceedings of the 7th International Joint Conference on Artificial Intelligence - Volume 2},
	pages = {674–679},
	numpages = {6},
	location = {Vancouver, BC, Canada},
	series = {IJCAI'81}
}

@InProceedings{spatial,
	author    = {Wang, Jiahao and Yuan, Yufeng and Zheng, Rujie and Lin, Youtian and Gao, Jian and Chen, Lin-Zhuo and Bao, Yajie and Zeng, Chang and Zhou, Yanxi and Long, Xiao-Xiao and Zhu, Hao and Zhang, Zhaoxiang and Cao, Xun and Yao, Yao},
	title     = {SpatialVID: A Large-Scale Video Dataset with Spatial Annotations},
	booktitle = {Proceedings of the IEEE/CVF Conference on Computer Vision and Pattern Recognition (CVPR)},
	month     = {June},
	year      = {2026},
	pages     = {42592-42603}
}

\end{document}